\documentclass[10pt,twocolumn,letterpaper]{article}
\usepackage[T1]{fontenc}
\usepackage[pagenumbers]{cvpr}
\usepackage{microtype}
\usepackage{multirow}
\usepackage{array}
\definecolor{cvprblue}{rgb}{0.21,0.49,0.74}
\definecolor{freeink}{HTML}{365C7D}
\definecolor{selectink}{HTML}{93501B}
\definecolor{redrawink}{HTML}{3E6947}
\definecolor{matchink}{HTML}{65507E}
\usepackage[pagebackref,breaklinks,colorlinks,allcolors=cvprblue]{hyperref}
\newcommand{\nb}{NB 2.1}
\newcommand{\pro}{Pro Image}
\newcommand{\qwen}{Qwen Edit}
\title{Image-Space Physical Problem Solving}
\author{Misora Sugiyama\textsuperscript{1} \qquad Toya Oyama\textsuperscript{2} \qquad Hirokatsu Kataoka\textsuperscript{3}\\[3pt]
{\normalsize \textsuperscript{1}New York University \qquad \textsuperscript{2}The University of Tokyo}\\
{\normalsize \textsuperscript{3}Visual Geometry Group, University of Oxford}}
\hypersetup{pdftitle={Image-Space Physical Problem Solving},
pdfauthor={Misora Sugiyama, Toya Oyama, Hirokatsu Kataoka},pdfsubject={Preprint}}
\begin{document}
\raggedbottom
\maketitle
\begin{abstract}
Can an image editor construct a physical intervention that works when executed? Motivated by studies of video generators and world models, we introduce WISP-Physics, a benchmark that tests static edits by replaying recovered strokes in unchanged original worlds. Eighty pairs of puzzles require holding a ball in a goal region (support) or guiding it there (redirection). Four response conditions, three editors, and two repetitions yield 3,840 outputs. The logged \texttt{gemini-nano-banana-2.1} endpoint achieves automatically resolved free-draw success of 41.3\% on support and 1.9\% on redirection, versus 72.5\% and 69.4\% for physical selection. Redraw with a valid solution image and coordinates reaches 99.4\% and 98.1\%. For this endpoint, the task gap narrows when selecting or reproducing interventions; selection also falls below visual matching in the same response format. Some drawings solve both paired worlds despite world-specific references. Known-plan controls reveal readout losses, and 1,204 of Qwen's 1,280 outputs remain unresolved. A separate Wan2.2 motion-prediction reference illustrates why goal agreement alone does not establish motion fidelity. Together, these results characterize action construction, candidate judgment, reproduction, and measurement reliability.
\end{abstract}

\section{Introduction}
Can an image editor construct a physical intervention that works? Video generation and learned world models study physical prediction and planning~\cite{motamed2026physicsiq,kang2025physicalworld,bruce2024genie,assran2025vjepa2}. Image editing poses a complementary question: can useful physical competence be expressed through a static intervention, without generating the ensuing motion? Executing the proposed geometry makes this question testable without requiring a temporally consistent video.

\begin{figure*}[t]
\centering
\includegraphics[width=\textwidth]{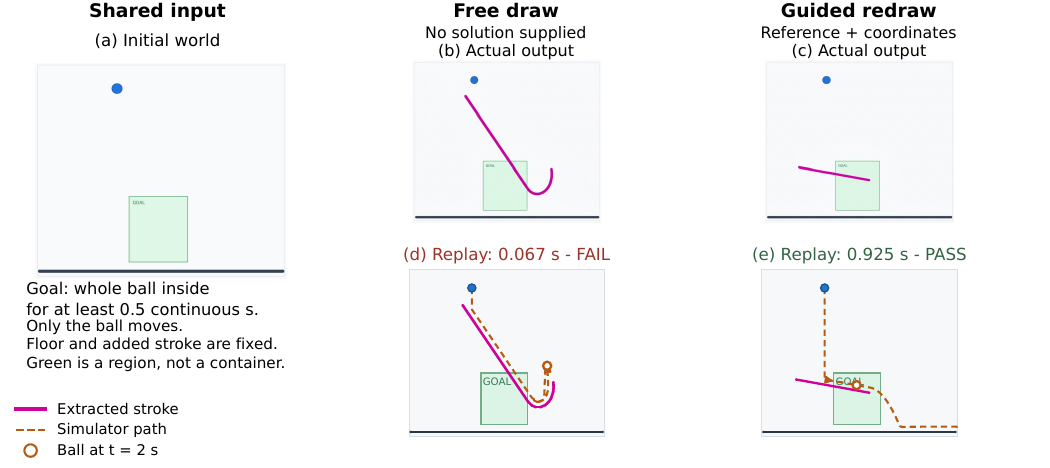}
\caption{\textbf{An edit must work when executed.} Top: shared input and actual NB outputs. Bottom: extracted strokes replayed in the unchanged world. Paths are simulator trajectories, not model predictions or feedback. Longest goal dwell is 0.067\,s versus 0.925\,s (required: 0.5\,s). This is the first eligible example by ID with free-draw failure and faithful successful redraw. Instruction bands are cropped.}
\label{fig:teaser}
\end{figure*}

WISP-Physics extends simulation-based action evaluation~\cite{bakhtin2019phyre,allen2020tools} to raster edits. An editor adds a stroke to a puzzle image without simulator feedback. We extract its geometry and execute it in the unchanged original world (Fig.~\ref{fig:teaser}). Any legal intervention that meets the goal is credited, including a shape unlike the reference; altering the depicted ball or goal cannot change the replayed task.

Our puzzles require holding a falling ball inside a goal region (support) or guiding it into a goal region (redirection). We compare free drawing, physical selection, guided redraw, and visual matching on the same boards. Paired worlds change one physical condition to reverse the successful candidate while keeping the candidate pool and order fixed; matching instead requires retaining a fixed reference's identity.

Across 80 pairs and 3,840 outputs, \nb{} succeeds on 41.3\% of support free drawings but only 1.9\% of redirections. Physical selection reaches 72.5\% and 69.4\%, respectively: for \nb{}, the large task difference appears in free drawing, which requires generating and rendering new geometry. Selection also falls below visual matching under the same response format. Meanwhile, some support drawings work in both paired worlds. These findings distinguish constructing, judging, and reproducing interventions.

We introduce an execution-based evaluation of image edits that credits successful interventions even when their geometry differs from the benchmark reference. Paired worlds and shared-board diagnostic conditions characterize performance across action construction, candidate selection, and supplied-solution reproduction. We report execution, validity, reproduction fidelity, and preservation separately, with known-plan controls and an audit to expose reading errors. A separate Wan2.2 motion-prediction reference distinguishes agreement on goal outcomes from motion fidelity.

\section{Related Work}
\paragraph{World models and physical reasoning.}
Genie learns interactive environments~\cite{bruce2024genie}, and V-JEPA 2 supports prediction and planning~\cite{assran2025vjepa2}. Physics-IQ and physical-law generalization tests examine the physical reliability of generated videos~\cite{motamed2026physicsiq,kang2025physicalworld}; denoising-step probes study video reasoning~\cite{wang2026demystifying}. Our Wan2.2 reference predicts motion after a supplied intervention; our main task constructs that intervention.

\paragraph{Prediction, intervention, and execution.}
IntPhys tests possible versus impossible events~\cite{riochet2022intphys}, Physion evaluates physical prediction~\cite{bear2021physion}, CLEVR provides controlled compositional scenes~\cite{johnson2017clevr}, and CLEVRER and CRAFT ask causal and counterfactual video questions~\cite{yi2020clevrer,ates2022craft}. PHYRE and Virtual Tools already evaluate interventions by executing body or tool placements~\cite{bakhtin2019phyre,allen2020tools}. We extend this evaluation principle to geometry recovered from raster edits, with paired worlds that reverse the successful candidate and controls for constructing, selecting, reproducing, and matching actions. 

\paragraph{Evaluating image edits.}
InstructPix2Pix and Qwen-Image enable instruction-based editing~\cite{brooks2023instructpix2pix,wu2025qwen}. MagicBrush supplies manually annotated edit triplets~\cite{zhang2023magicbrush}; EditBench evaluates inpainting through object, attribute, and scene changes~\cite{wang2023editbench}. KRIS-Bench, RISEBench, RE-Edit, and PhyEditBench extend evaluation toward knowledge, reasoning, and physical constraints~\cite{wu2025kris,zhao2025rise,ding2026reedit,guo2026phyedit}. WISP separates worksheet correctness, preservation, and format~\cite{sugiyama2026wisp}. We retain separate measurements while testing recovered actions in the original world.

\paragraph{Reasoning with visual artifacts.}
Visual Sketchpad provides drawing tools~\cite{hu2024visualsketchpad}; MVoT generates visual reasoning traces~\cite{li2025mvot}; Thinking with Generated Images uses visual subgoals and self-critique~\cite{chern2025thinkingimages}. Visual Planning studies image-sequence navigation~\cite{xu2026visualplanning}, and SketchVLM uses SVG annotations~\cite{collins2026sketchvlm}. Our off-the-shelf editor evaluation instead measures whether a generated artifact functions as an intervention. 

\section{WISP-Physics Benchmark}
\label{sec:benchmark}
\subsection{Worlds, actions, and goals}
Each initial world is rendered as a $1024\times1024$ image. A blue ball starts at rest under downward gravity. Dark surfaces and the added magenta stroke are fixed solids; the green goal is non-solid. The image text states these motion/solidity roles. External instructions additionally specify initial rest, a non-solid pale border, and no invisible floor. This makes the intended game conventions explicit (Supplementary Sec.~S9).

Pymunk 7.1.0~\cite{pymunk} executes round-ended stroke segments for six seconds, with gravity $(0,900)$, a $1/240$-second step, and 30 solver iterations. The ball radius is 20 pixels, mass one, friction 0.6, and elasticity 0.05. Coordinates increase rightward/downward. Replay uses the stored original scene, never the edited background.

\textbf{Support} requires the entire ball to remain inside the goal continuously from $t=4$ to $t=6$ seconds. \textbf{Redirection} requires the entire ball to remain inside for at least 0.5 continuous seconds during the six-second run; leaving later is allowed. These goals contrast sustained holding with trajectory modification under a shared action interface and one-body world. The 0.5-second arrival criterion was fixed in the instructions and scorer before main generation; it is not a universal physical standard. Support tests finite-horizon holding, not permanent equilibrium. Section~\ref{sec:goal_sensitivity} examines sensitivity.

An intervention is one open, connected, unbranched magenta stroke: straight, bent, or curved, without loops or self-intersections. Its requested width is 12 pixels, centerline length 60--1,300 pixels, and polyline representation at most 256 points. It must remain inside the drawing area and avoid initial ball/surface overlap. Background edits never change the replayed world.

\begin{figure}[t]
\centering
\includegraphics[width=\columnwidth]{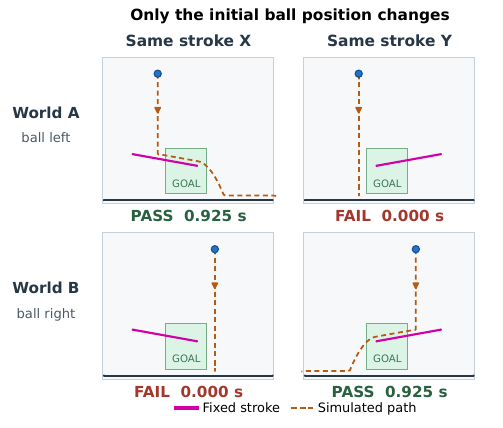}
\caption{\textbf{Changing the world reverses which stroke succeeds.} In this pair, only the initial ball position changes; columns reuse strokes $X/Y$. Stored simulator replays show longest whole-ball goal dwell (pass: at least 0.5\,s). Two further candidates fail in both worlds. Instruction bands are omitted.}
\label{fig:pairs}
\end{figure}

\subsection{One-factor pairs and verified references}
Each task has 40 pairs: ten each changing horizontal ball position in free fall, ball position with a fixed deflector, horizontal deflector position, or deflector tilt. Only the declared ball coordinate or fixed segment changes; other objects remain fixed. ``Roof'' denotes the fixed deflector in implementation labels. Paired changes and most references use left--right reflections under unchanged laws; geometric shortcuts remain possible.

Each pair (Fig.~\ref{fig:pairs}) has two world-specific successful actions, $X$ and $Y$, and two shared unsuccessful alternatives, $N_1$ and $N_2$. If $F(w,a)$ denotes the binary simulator goal predicate, construction enforces
\begin{equation}
\begin{split}
F(w_A,X)&=1,\quad F(w_B,X)=0,\\
F(w_A,Y)&=0,\quad F(w_B,Y)=1,\\
F(w_s,N_j)&=0\quad(s\in\{A,B\},\ j\in\{1,2\}).
\end{split}
\label{eq:pair}
\end{equation}
No-edit execution fails on all 160 states. Distractors are shifted or tilted reference variants and their mirrors, screened for failure under finite geometric and time-step perturbations. No minimum negative dwell margin is imposed (Supplementary Sec.~S3). Vertex counts are matched when a reference gains a return arm; perceptual difficulty is not calibrated. Free drawing may find actions that work in both states.

References are screened before generation: support holds for at least three final seconds; redirection dwell is at least 0.8 seconds. A finite battery of translations, endpoint changes, bends, rotations, and widths must retain safety margins; PNG/JPEG extraction and time-step checks also pass (Supplementary Sec.~S13). This reduces reliance on fragile solutions without proving robustness to all deformations.

The 160 layouts have fingerprints absent from exploration but reuse developed mechanisms: new layouts, not unseen laws. Prompts, conditions, and inputs were frozen before generation; no boards are filtered by model performance.

\subsection{Four conditions on the same boards}
\label{sec:conditions}
\begin{figure*}[t]
\centering
\includegraphics[width=\textwidth]{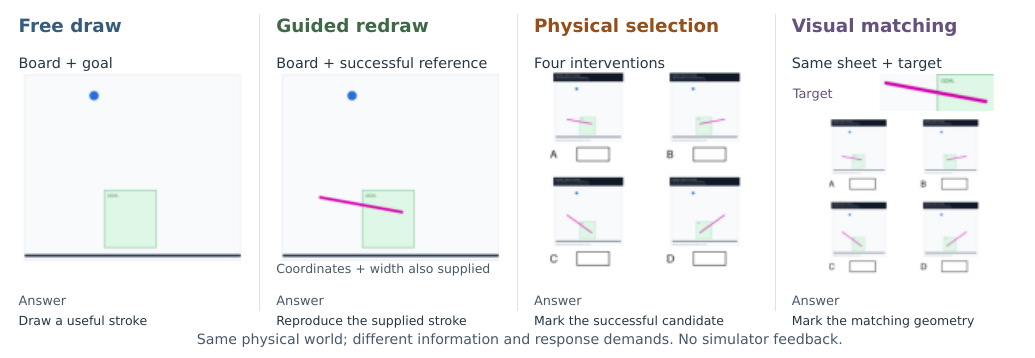}
\caption{Four conditions, different supplied information. Archived input crops illustrate construction, oracle reproduction, physical selection, and identity matching. Both choices use the red-mark interface. Redraw also receives the initial board and coordinate/width text. Instruction bands are omitted and the matching reference is cropped around its stroke for display; complete prompts appear in Supplementary Sec.~S9.}
\label{fig:conditions}
\end{figure*}

Figure~\ref{fig:conditions} shows the supplied information and required responses. Free draw accepts any legal successful action; reference distance is irrelevant. Physical selection executes the chosen stored geometry, removing intervention rendering from the response while retaining candidate perception and sheet editing. Guided redraw supplies both the successful image and JSON points/width; their individual contributions cannot be separated. It is an oracle-information diagnostic, not an unaided competitor.

Visual matching asks for geometric identity, ignoring physical success. Targets include failing candidates and show the exact geometry at full resolution; candidate panels are downsampled. The target stays fixed across states within a repetition and is reassigned between repetitions.

Each condition has two requests without previous state, answer, or feedback. Labels are balanced and permuted between repetitions but fixed within a pair. Joint-state analyses pair equal repetition indices by convention; they do not measure within-session adaptation. Both repetitions are retained, not best-of-two. Supplementary Sec.~S9 specifies the prompts and image order.
\section{Measurement and Experimental Setup}
\label{sec:evaluation}
\subsection{From pixels to a result}
For drawing, a fixed chroma-based extractor measures the magenta centerline and width and checks components, connectivity, branches, loops, and the drawing region. It does not snap to a reference, remove branches, or select a largest component. Detected violations and ambiguous readings are pooled as unresolved; post-hoc validity flags remain separate. Readable strokes execute at their measured width.

Functional execution admits measured widths of 4--32 pixels; requested-width fidelity instead requires 9--15 pixels around the nominal 12. Geometry uses a fixed five-pixel engineering allowance, not a statistical confidence interval. An executable thick stroke may therefore succeed functionally while violating width fidelity.

Choice decoding verifies labels and frames before locating a red mark. Multiple boxes, substantial outside marks, or unverified layouts remain unresolved; size and margins are separate checks. Images are $1024\times1024$ with $300\times300$ candidate panels, without output registration or resizing. All conditions edit the first image.

\emph{Functional success} tests the simulator goal; \emph{response validity} tests action/mark admissibility and readability. \emph{Reproduction fidelity} compares redraw geometry and width with the supplied operation. \emph{Preservation} checks the ball, surfaces, goal interior, border, text bands, and remaining background. Its labels---``consistent with checked regions,'' ``changed,'' or ``inconclusive''---do not guarantee semantic preservation of the whole image.

Here, ``resolved'' denotes an automatic label, not human verification. For received images, $S$, $F$, and $U$ denote successes, failures, and unresolved outputs, with $N=S+F+U$. Structured rates instead use 160 planned requests per task, including invalid and held requests. For images we report $S/N$ and the uncertainty envelope
\begin{equation}
\left[\frac{S}{N},\frac{S+U}{N}\right].
\label{eq:envelope}
\end{equation}
This deliberately permissive envelope includes possible contract violations pooled into $U$. It bounds reassignment of missing labels, not physical ability, and cannot correct erroneous assigned labels. It is distinct from sampling uncertainty. Primary counts use all outputs rather than rewarding low readability with a favorable denominator.

\subsection{Models and repeated generation}
The logged endpoints are \texttt{gemini-nano-banana-2.1} (\nb{}) and \texttt{gemini-3-pro-image} (\pro{}), plus \texttt{Qwen/Qwen-Image-Edit-2511} (\qwen{})~\cite{wu2025qwen,qwen2511}. This set combines API-hosted editors with a locally runnable open-weight comparator: three systems from two provider/model families. They receive identical files and prompts, but Qwen's vision-language path internally uses 384-pixel images (Supplementary Sec.~S5).

Qwen uses revision \texttt{6f3ccc0b56e4}, 40 steps, true CFG 4.0, bfloat16, and recorded seeds, without added training or quantization. Google uses 1K image output and no user seed; its endpoints have no immutable version. November 5--7, 2026 runs recovered all 3,840 images after eight failures, retaining first received images and failure history. These are recovery-completed outcomes. Counting the incomplete response as failure reduces Pro support redraw from 124 to 123/160. Supplementary Sec.~S13 records settings and failure types.

The design is $80$ pairs $\times2$ states $\times4$ conditions $\times2$ repetitions $\times3$ editors. Each model--task--condition cell has 160 outputs from 40 pairs. We average within pairs, then use 10,000 shared pair-bootstrap resamples for 95\% percentile intervals and contrasts. Intervals describe these families, may under-cover near extrema, and are omitted when no outputs resolve; ten-pair strata are descriptive.

\subsection{Controls and audit status}
Each state has 50 legal random actions cycling through straight, bent, and quadratic curves: 8,000 own-state and 8,000 counterpart executions. This explicit sampler does not measure the full solution-space volume. Rendered valid references control extraction and execution. Separately, \texttt{gemini-3.1-pro-preview} predicts a 12-pixel JSON polyline from the board and rules without a reference. Of 320 planned requests, 318 are scored and two remain communication-unknown. We execute coordinates directly, then deterministically render legal plans and re-extract them. This post-hoc system changes model and interface together, not just the decoder (Supplementary Sec.~S4).

The main extractor and original labels are preserved. A post-hoc CPU review flags response-contract violations across threshold settings, separately from ambiguous interpretation. These flags do not replace unknown primary labels with physical failures.

One author audited 120 fixed outputs, ten per editor/condition, with model names and labels hidden but extraction overlays visible. AI explained the rubric; one case received outcome-informed guidance and is excluded from overlay, format, and preservation summaries. This is not independent validation or human solving accuracy (Supplementary Sec.~S7).
\section{Results}
\label{sec:results}
\begin{table*}[t]
\centering
\caption{\textbf{Frozen content and format outcomes.} Success / failure / unresolved (format-pass), out of 160. Drawing format-pass equals resolved admissibility ($S+F$); otherwise admissibility is unestablished. Choice format checks count, size, and margins, separately from content. Neither includes width fidelity or preservation. Matching measures identity.}
\label{tab:counts}
\begin{tabular}{llrrrr}
\toprule
Editor & Task & Free draw & Redraw & Select & Match \\
\midrule
NB 2.1 & Support & 66/90/4 (156) & 159/1/0 (160) & 116/44/0 (160) & 138/22/0 (160) \\
NB 2.1 & Redirect & 3/154/3 (157) & 157/1/2 (158) & 111/48/1 (160) & 149/11/0 (159) \\
\midrule
Pro Image & Support & 24/110/26 (134) & 124/21/15 (145) & 35/124/1 (159) & 68/92/0 (160) \\
Pro Image & Redirect & 3/145/12 (148) & 100/27/33 (127) & 41/117/2 (158) & 88/72/0 (160) \\
\midrule
Qwen Edit & Support & 0/0/160 (0) & 33/17/110 (50) & 0/0/160 (1) & 0/0/160 (0) \\
Qwen Edit & Redirect & 0/0/160 (0) & 8/18/134 (26) & 0/0/160 (1) & 0/0/160 (1) \\
\bottomrule
\end{tabular}
\end{table*}

\subsection{Task difficulty changes with the response condition}
\begin{figure*}[t]
\centering
\includegraphics[width=\textwidth]{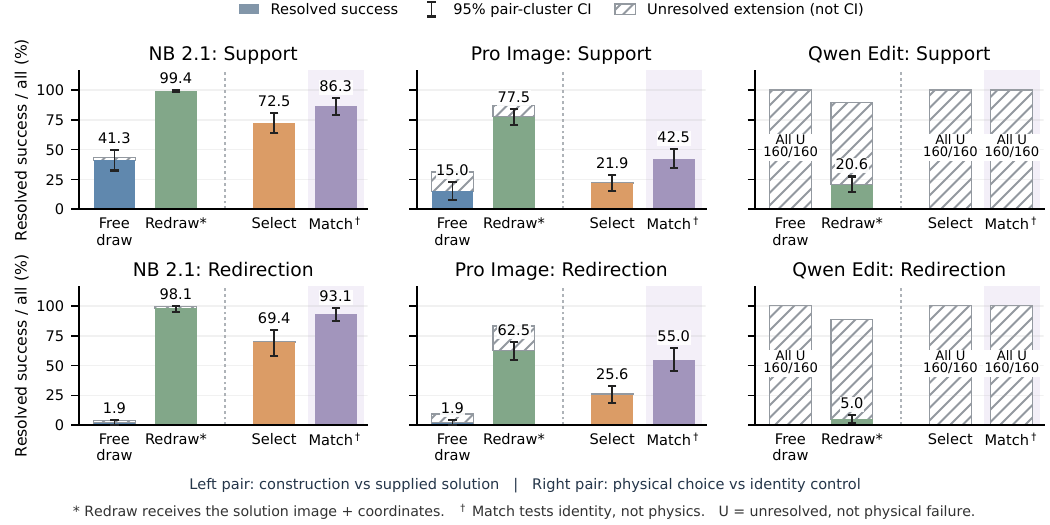}
\caption{\textbf{Construction vs. supplied-solution redraw; physical selection vs. identity matching.} Resolved successes / 160 outputs. Whiskers: 95\% pair-cluster bootstrap intervals, omitted when no outputs resolve. Hatching assigns all unresolved outputs to success (sensitivity bounds, not confidence intervals).}
\label{fig:rates}
\end{figure*}

Table~\ref{tab:counts} reports all outcomes; Figure~\ref{fig:rates} gives cluster intervals. Oracle redraw raises NB's support/redirection successes from 66/3 to 159/157 out of 160 per task. Pro's corresponding counts rise from 24/3 to 124/100.

The support--redirection difference for NB is 39.4 percentage points in free drawing, versus 3.1 points in selection and 1.3 points in redraw. For NB, the largest task difference appears when generating and rendering a new action. Redraw supplies the solution image and coordinates; all 160 reference PNGs are readable and successful under replay.

Even assigning all unresolved free drawings to success and redraws to failure leaves the gap: free-draw upper bounds are 43.8\%/3.8\% for NB and 31.3\%/9.4\% for Pro (support/redirection), below their redraw rates.

Random legal actions succeed on 101/4,000 support cases (2.53\%; pair-bootstrap interval 2.03--3.03\%) and 99/4,000 redirection cases (2.48\%; 2.00--2.98\%). Both Google free-draw redirection rates (1.9\%) are numerically close, but random actions bypass decoding and are not uniform over curves.

\subsection{Selection and matching reveal different limitations}
Physical selection increases \nb{}'s resolved success to 72.5\% for support and 69.4\% for redirection. Its matching rates are 86.3\% and 93.1\%. The matching-minus-selection differences are 13.8 points (95\% interval 5.0--23.1) and 23.8 points (11.3--36.9). Both use the same red-mark response format. The gap therefore extends beyond placing an answer mark, while the conditions differ in the evidence and judgments they require.

\pro{} reaches 21.9\% and 25.6\% in selection (95\% intervals 15.0--28.8 and 18.8--33.1), versus 42.5\% and 55.0\% in matching. Its selection intervals include the uniform four-way reference of 25\%. Limited matching performance also makes its selection errors less specific to physical judgment.

\begin{table}[t]
\centering\small
\caption{\textbf{Paired-state behavior.} Both: correct in both states out of 80 pair--repetition trials (40 pairs). Change/Same: identity changes/is retained among jointly decoded trials. S/R: support/redirection. Correct selection changes identity; matching retains it. Independent uniform choices give 6.25\% both-correct and 75\% changes.}
\label{tab:pairs}
\begin{tabular}{llrrr}
\toprule
Editor / task & Condition & Both & Change & Same \\
\midrule
NB 2.1 / S & Select & 42/80 & 76/80 & 4/80 \\
NB 2.1 / S & Match & 65/80 & 8/80 & 72/80 \\
NB 2.1 / R & Select & 45/80 & 72/79 & 7/79 \\
NB 2.1 / R & Match & 71/80 & 7/80 & 73/80 \\
Pro Image / S & Select & 5/80 & 51/79 & 28/79 \\
Pro Image / S & Match & 18/80 & 48/80 & 32/80 \\
Pro Image / R & Select & 6/80 & 49/78 & 29/78 \\
Pro Image / R & Match & 27/80 & 41/80 & 39/80 \\
\bottomrule
\end{tabular}
\end{table}

NB changes selection in 76/80 jointly decoded support trials and 72/79 redirection trials; both answers are correct in 42/80 and 45/80 (Table~\ref{tab:pairs}). Joint accuracies are 52.5\% (interval 40.0--65.0) and 56.3\% (42.5--68.8), versus products of the two per-state marginal rates of 52.4\% and 48.1\% (unresolved counted incorrect). These joint rates also reflect shared problem difficulty. Matching retains identity in 72/80 and 73/80, with both correct in 65/80 and 71/80.

Pro solves both selection states in 5/80 support and 6/80 redirection trials; independent uniform guessing expects 5/80 but does not model its position bias. Matching preserves identity in 32/80 and 39/80. Changing selection is necessary but insufficient.

Post-hoc nearest/farthest centerline heuristics using the ball or goal score at most 37.5\% on support and 36.3\% on redirection (Supplementary Sec.~S8). These privileged-coordinate checks use uniform tie-breaking; reflection- or side-based shortcuts remain possible. Pro selects box A in 80/159 decoded support queries despite balanced labels.

\subsection{Scene changes and solution specificity}

Figure~S4 in the supplement details the variation in \nb{}'s free-draw support: 29/40 resolved successes for free-fall ball position, versus 3/40 for deflector tilt. Support selection is steadier, at 26--31/40 across strata. Redirection selection yields 18--33/40, versus 0--2/40 for free drawing. These ten-pair strata show that constructing and recognizing an effective action respond differently to the scene changes.

We replay each measured drawing unchanged in the counterpart world, conditional on legality in both. For \nb{} support free drawing, 154/160 are eligible: 43 succeed only in their own state, nine only in the counterpart, and 23 in both. Pro has 129 eligible outputs: six own-only, 18 counterpart-only, and 17 both. Among these 129, Pro succeeds more often in the counterpart (35) than its own state (23); its 24th own-state success is cross-illegal. 

\begin{figure}[t]
\centering
\includegraphics[width=\columnwidth]{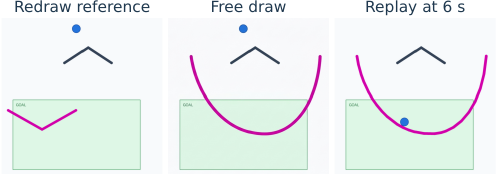}
\caption{\textbf{A successful alternative to the reference.} An archived NB free drawing forms a U-shaped support, unlike the redraw reference (not supplied in free drawing). It holds the ball throughout 4--6\,s in both paired worlds. The overlay-visible, single-author audit judged preservation; the automatic check is inconclusive. The right panel is a simulator replay, and crops share a scale.}
\label{fig:alternative}
\end{figure}

Only one of 159 successful NB support redraws and none of 157 redirection redraws works in the counterpart, reflecting the supplied solutions. The 23 free-draw support outputs that work in both worlds illustrate a wider set of effective actions: a changed world need not require a changed free-draw response. Post-hoc comparison finds all 96 automatically scored successful Google free drawings outside the five-pixel geometric tolerance of their same-state references; 47 also satisfy requested-width fidelity. This illustrates why reference agreement and functional success should be evaluated separately. Figure~\ref{fig:alternative} shows one audited U-shaped support; Supplementary Sec.~S14 gives the width breakdown and example selection.

\subsection{Functional redraw is not exact reproduction}
\begin{table}[t]
\centering\small
\caption{\textbf{Redraw has two distinct outcomes.} Counts out of 160 outputs per row. Functional: simulator success. Geometry: endpoint and Hausdorff error within five pixels. Both fidelities: geometry and width within 9--15 pixels. In these data, every geometry-tolerant output is a resolved functional success; the converse does not hold. Neither test includes whole-image preservation.}
\label{tab:fidelity}
\begin{tabular}{llrrr}
\toprule
Editor & Task & Func. & Geom. & Geom.+width \\
\midrule
NB 2.1 & Support & 159 & 155 & 154 \\
NB 2.1 & Redirect & 157 & 151 & 151 \\
Pro Image & Support & 124 & 97 & 97 \\
Pro Image & Redirect & 100 & 49 & 49 \\
Qwen Edit & Support & 33 & 29 & 27 \\
Qwen Edit & Redirect & 8 & 5 & 5 \\
\bottomrule
\end{tabular}
\end{table}

Table~\ref{tab:fidelity} separates execution from reproduction. Pro has 100 functional redirection redraw successes, but only 49 meet geometric tolerance. Requiring both geometry and width fidelity retains 154/160 support and 151/160 redirection redraws for NB.

\subsection{Sensitivity to arrival duration and candidate margins}
\label{sec:goal_sensitivity}
The redirection instruction stays at 0.5 seconds. Post-hoc thresholds of 0.25/0.5/1/2 seconds retain redraw $>$ selection $>$ free draw for both Google endpoints; NB selection qualifies on 137/111/82/63 trajectories. These are not revised choice accuracies: thresholds can admit multiple or no correct candidates (Supplementary Secs.~S1--S3).

One failing candidate reaches 0.4917 seconds. Excluding pairs with failing-candidate dwell above 0.25 seconds retains 29/40 pairs (116 outputs/condition). Original-criterion free/selection/redraw counts are 2/93/113 for NB and 1/30/67 for Pro. This candidate-based restriction changes the mechanism mix and supplements the full evaluation.

\subsection{Predicted coordinates and the raster interface}
\begin{figure}[t]
\centering
\includegraphics[width=\columnwidth]{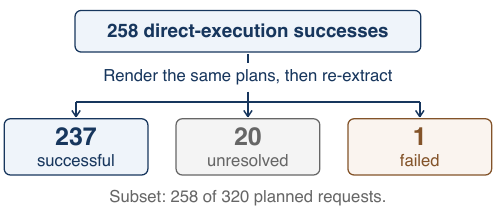}
\caption{\textbf{Holding predicted plans fixed.} Of 258 plans successful under direct execution, 237 remain successful after deterministic rendering and frozen extraction; 20 become unresolved and one fails. This subset comes from 320 planned requests; Table~\ref{tab:structured} gives full counts.}
\label{fig:json_flow}
\end{figure}

\begin{table}[t]
\centering\small
\caption{\textbf{Same boards, different systems: reference, not ablation.} Counts per 160 planned requests. S: support; R: redirection. JSON uses a separate model, not the image editor's internal plan. ``Held'' denotes communication-unknown requests. Four redirection JSON actions are invalid and are not rasterized. Full failure accounting appears in Supplementary Sec.~S4.}
\label{tab:structured}
\begin{tabular}{llrr}
\toprule
System / execution & Task & Success & Unresolved / held \\
\midrule
NB free draw & S & 66 & 4 / 0 \\
Pro free draw & S & 24 & 26 / 0 \\
JSON direct & S & 156 & 0 / 1 \\
JSON raster & S & 141 & 15 / 1 \\
\midrule
NB free draw & R & 3 & 3 / 0 \\
Pro free draw & R & 3 & 12 / 0 \\
JSON direct & R & 102 & 0 / 1 \\
JSON raster & R & 96 & 15 / 1 \\
\bottomrule
\end{tabular}

\end{table}

The structured-action system directly succeeds on 156/160 support and 102/160 redirection requests (97.5\% and 63.8\%; Table~\ref{tab:structured}). Rendering legal plans yields 141 and 96 automatically scored successes. Of 258 direct successes, 20 become unresolved and one fails after re-extraction; ten direct failures also become unresolved. Figure~\ref{fig:json_flow} follows the same successful plans through rasterization: the frozen reader can lose assessability even with known geometry. JSON fixes width to 12 pixels; image execution admits measured widths of 4--32.

The 20 unresolved successful plans comprise 19 bend-related skeleton-branch cases and one rule-boundary uncertainty. On synthetic controls, the frozen reader measures 57/78 permitted strokes and accepts none of 54 invalid cases. An alternative extractor setting exceeds the five-pixel error allowance and is not adopted. The controlled comparison holds the predicted action fixed through rendering and extraction. Supplementary Secs.~S4--S6 provide details and exploratory Open Vision Banana/FLUX checks~\cite{jadon2026ovb}.

\subsection{Qwen and preservation expose measurement limits}

Qwen has 1,204/1,280 unresolved outputs (Supplementary Fig.~S5), including all selection, matching, and free-draw outputs. Redraw yields 33 support and eight redirection successes, with 110 and 134 unresolved. Low assessability leaves physical competence undetermined for this configuration.

A CPU recheck of all 1,280 outputs flags 1,009 unknowns for provisional contract violations; 195 remain ambiguous (Supplementary Sec.~S5). The fixed audit does not validate all flags; primary labels remain unchanged.

40/40 decoded identities match the author's reading and 42/42 eligible overlays are visually aligned; overlays expose the automatic reading, and ratings without extraction are excluded. Format agrees in 98/102 cases (excluding the consulted case and 17 drawings without extraction); four automatic passes are judged noncompliant, including one functional success. Original scores remain unchanged. Excluding the consulted case, 38/81 change flags are judged preserved; 37 are choice sheets. All 1,920 choice sheets are flagged changed, making that check uninformative within choice conditions; 1,114/1,920 drawings are inconclusive. Preservation remains an unvalidated diagnostic, separate from reported functional success. Supplementary Sec.~S7 and Fig.~S1 give disagreement examples.

\subsection{Motion prediction as a separate reference}
\label{sec:wan_reference}
\begin{figure}[t]
\centering
\includegraphics[width=\columnwidth]{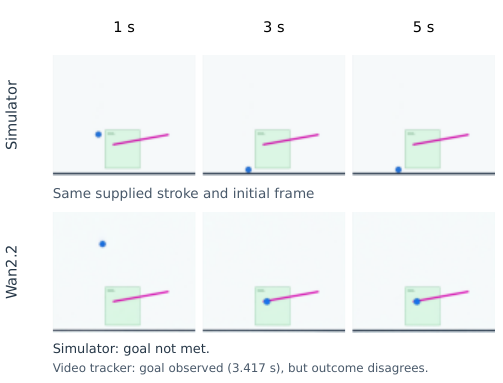}
\caption{Goal attainment is not prediction accuracy. Redirection B, short prompt, seed 20261117: the simulator fails, while the generated video has a frozen goal-pass observation. Frames share timestamps and scale. The tracker records 3.417\,s nominal dwell; this does not verify physical accuracy.}
\label{fig:wan_reference}
\end{figure}

Wan2.2-TI2V-5B~\cite{wan22modelcard} predicts motion after a supplied intervention. The initial 32 clips cross two boards, four candidates, two prompts, and two seeds; always predicting failure agrees on 24/32 outcomes. The reader yields four simulator-outcome agreements, two disagreements, and 26 unresolved clips. Its sole goal-pass is for a failing candidate (Fig.~\ref{fig:wan_reference}).

A balanced expansion on eight Wan-unused states uses one successful and one failing candidate each, two prompts, and one seed. Its 32 clips yield 3/2/27 agreements/disagreements/unresolved, including one agreement on success; the two outputs agreeing on failure leave the ball nearly stationary. The reader leaves 3/8 initial and 7/16 additional simulator controls unresolved when balls leave the crop. Supplementary Secs.~S11 and S15 separate scene-gated outcomes, trajectory error, and coverage. Different model tasks and readout limits preclude an image--video ranking.

\section{Discussion and Limitations}
For NB, the support--redirection gap is substantially larger in free drawing than in selection or guided redraw. Pro's redraw gap does not narrow, and its selection is near chance: the pattern is model-dependent. Conditions differ in chance baselines and supplied evidence, so they contrast task demands rather than isolate reasoning modules. Simulator-verified action supervision is one testable route to reducing the free-draw deficit.

Free drawing accepts any legal action that meets the goal. Twenty-three NB support outputs solve both paired states, while the references are world-specific by construction. These are shared solutions, not evidence of sensitivity to the changed factor. The U-shaped support in Fig.~\ref{fig:alternative} illustrates why execution can credit geometry unlike the reference. Redraw additionally requires faithful reproduction: Pro's 100 functional redirection successes include only 49 within geometric tolerance. Function and reproduction thus remain distinct requirements.

The scope is two goals, four geometric changes, one moving body, and fixed strokes. High-coverage editors share a provider; Qwen's 1,204 unresolved outputs leave its physical performance largely unmeasured. The single-author audit and unvalidated preservation checks limit measurement confidence. Reflection shortcuts and position bias remain possible. Broader scenes, model coverage, and independently validated readout remain priorities.

\section{Conclusion}
By executing raster edits in unchanged worlds, we contrast constructing, selecting, and reproducing physical interventions. For NB, the free-draw support--redirection gap narrows in selection and redraw, while selection remains below visual matching under the same response format; Pro shows a different pattern. Some free drawings solve both paired worlds despite world-specific references. Known-plan controls show that raster extraction can alter measured outcomes for fixed actions. Evaluation should therefore credit any legal solution by executing it and distinguish physical failure from unresolved readout.

\section*{Acknowledgments}
This work was conducted as part of the Experts in Information Science Program at the National Institute of Informatics (NII), with financial support provided by NII.

{
\small
\bibliographystyle{ieeenat_fullname}
\bibliography{references,references_wan}
}
\clearpage
\setcounter{section}{0}
\setcounter{subsection}{0}
\setcounter{table}{0}
\setcounter{figure}{0}
\setcounter{equation}{0}
\renewcommand{\thesection}{S\arabic{section}}
\renewcommand{\thesubsection}{\thesection.\arabic{subsection}}
\renewcommand{\thetable}{S\arabic{table}}
\renewcommand{\thefigure}{S\arabic{figure}}
\renewcommand{\theequation}{S\arabic{equation}}
\renewcommand{\theHsection}{supp.\arabic{section}}
\renewcommand{\theHsubsection}{\theHsection.\arabic{subsection}}
\renewcommand{\theHtable}{supp.\arabic{table}}
\renewcommand{\theHfigure}{supp.\arabic{figure}}
\renewcommand{\theHequation}{supp.\arabic{equation}}
\twocolumn[{\centering\Large\bfseries Supplementary Material\par\vspace{1em}}]
\phantomsection
\addcontentsline{toc}{section}{Supplementary Material}
This supplement reports automatic results, a completed 120-output single-author measurement audit, and exploratory diagnostics. Human observations are reported separately; the archived scores are unchanged.

Sections~S1--S3 examine temporal thresholds and candidate margins. Sections~S4--S6 cover structured actions, raster recovery, and open-model diagnostics; S7--S10 document the audit, shortcut checks, prompts, and rubric. The initial video reference is in S11, scene-specific results and implementation details in S12--S13, and alternative functional drawings in S14. Section~S15 adds a separate video cohort on eight previously Wan-unused states, preserving the earlier results.

\smallskip\noindent\textbf{Code and data availability.}
The evaluation code and experimental data for WISP-Physics have not yet been publicly released. Sections~\ref{sec:supp-prompts} and~\ref{sec:extra-implementation} describe the prompts and implementation details, respectively.

\section{Dwell-time sensitivity of redirection}
\label{sec:supp-dwell}
This section reports post-hoc CPU analyses of the frozen main experiment. The original images, prompts, reference actions, and primary scores are unchanged. No additional model requests or image generations are used for these analyses. The analysis tests dependence on the goal predicate; it is not a new evaluation in which models receive revised goals.

\subsection{Primary objective and measurement}
The world contains one moving ball under downward gravity. Existing dark surfaces and the added stroke are fixed solids. The green goal rectangle is a non-solid scoring region, not a cup or a collision boundary. The initial world is reconstructed from its stored specification, so changes to the generated background cannot move the goal or add physical walls.

The redirection instruction requires the \emph{entire} ball to be inside the goal for at least 0.5 continuous seconds during a six-second run. It explicitly allows leaving afterwards. Both the external prompt and the input image state the 0.5-second requirement. Support instead requires uninterrupted containment from $t=4$ to $t=6$ seconds. These are finite-horizon arrival and holding objectives, respectively; neither establishes indefinite stability. The analyses below concern redirection only.

The 0.5-second value is an operational task definition set before main generation, not an optimized or universal physical standard. We report sensitivity rather than replacing it after observing model outputs. If $D_i$ is the maximum continuous whole-ball dwell time of an admissible action $i$, the alternative predicate is
\begin{equation}
  F_i(\tau)=\begin{cases}1,&D_i\geq\tau,\\0,&D_i<\tau.\end{cases}
\end{equation}
The stored $D_i$ is measured at every fixed simulation step, with consecutive in-goal states delimiting dwell intervals; it is not estimated from the 20-fps replay GIF. The implementation uses a \texttt{1e-12}-second numerical allowance in threshold comparisons. Only actions with established execution eligibility contribute a resolved result. Original unresolved outputs remain unresolved at every threshold.

\subsection{Existing-output comparison}
Table~\ref{tab:supp-dwell} reports counts at $\tau\in\{0.25,0.5,1,2\}$ seconds. Each row comprises 40 base pairs, two states per pair, and two repetitions: 160 outputs, not 160 independent problems. Matching is excluded because its target is visual identity rather than physical success. The two API runs are denoted \nb{} (\texttt{gemini-nano-banana-2.1}) and \pro{} (\texttt{gemini-3-pro-image}); \qwen{} denotes \texttt{Qwen/Qwen-Image-Edit-2511}.

\begin{table*}[t]
\centering
\caption{\textbf{Post-hoc dwell-time sensitivity.} Counts of existing redirection actions satisfying each threshold, out of 160 outputs per row. All models were instructed to meet 0.5 seconds. $U$ is the unchanged unresolved count; dashes indicate zero assessment coverage, not measured physical failure. For selection, entries describe the executed chosen action under a different predicate, not accuracy on a newly constructed selection task.}
\label{tab:supp-dwell}
\begin{tabular}{llrrrrr}
\toprule
Model & Condition & $0.25$ & $0.5$ & $1.0$ & $2.0$ & $U$ \\
\midrule
NB 2.1 & Free draw & 18 & 3 & 1 & 1 & 3 \\
 & Selection & 137 & 111 & 82 & 63 & 1 \\
 & Redraw & 158 & 157 & 97 & 75 & 2 \\
\midrule
Pro Image & Free draw & 24 & 3 & 2 & 1 & 12 \\
 & Selection & 51 & 41 & 29 & 20 & 2 \\
 & Redraw & 104 & 100 & 57 & 41 & 33 \\
\midrule
Qwen Edit & Free draw & -- & -- & -- & -- & 160 \\
 & Selection & -- & -- & -- & -- & 160 \\
 & Redraw & 10 & 8 & 6 & 4 & 134 \\
\bottomrule
\end{tabular}

\end{table*}

Absolute success counts depend substantially on the threshold. For example, \nb{} free drawing changes from 18 at 0.25 seconds to three at 0.5 seconds and one at one second; guided redraw changes from 158 to 157 to 97. For both API runs, the aggregate ordering redraw $>$ selection $>$ free drawing persists at all four tested thresholds. This is a descriptive ordering, not a claim of statistically significant differences, threshold-independent rates, or a decomposition of internal reasoning and rendering.

\qwen{} has no executable free-draw or selection outputs under the frozen evaluator. Only 26 redraw outputs are executable, while 134 remain unresolved. Its entries therefore cannot support a ranking of physical competence against the other systems. None of these analyses establishes correctness of the raster extractor or background-preservation labels; those require separate validation.

\section{Candidate uniqueness and reference margins}
\label{sec:supp-candidates}
We replay all four stored candidate operations in each of the 80 redirection states, together with the reference and no-edit control. These states arise from 40 base pairs. The two repetitions use identical operation sets with different label permutations, which we verify before counting each state once. The scene, candidate, and reference files are checked against the frozen bank manifest. The saved main-result file is unchanged after analysis.

At the primary 0.5-second threshold, all 80 states retain exactly one successful candidate and all references succeed. No-edit execution fails in every state at all four thresholds in Table~\ref{tab:supp-candidates}. Reducing the threshold to 0.25 seconds makes two candidates successful in 24 states. Increasing it to one second leaves 30 states with no successful candidate; at two seconds, 42 states have none. These changes invalidate a direct reinterpretation of the original ``select one'' answers as accuracy on a different task. They also explain why increasing the threshold after generation would require reconstructing the candidate pools and giving models revised instructions.

\begin{table}[t]
\centering
\caption{\textbf{Candidate sets under alternative dwell criteria.} Numbers of states with zero, one, or two successful candidates; the last column counts successful references. Each row totals 80 states across the three candidate-count columns. No state has three or four successful candidates.}
\label{tab:supp-candidates}
\begin{tabular}{rrrrr}
\toprule
$\tau$ (s) & Zero & One & Two & Reference \\
\midrule
0.25 & 0 & 56 & 24 & 80 \\
0.5 & 0 & 80 & 0 & 80 \\
1.0 & 30 & 50 & 0 & 50 \\
2.0 & 42 & 38 & 0 & 38 \\
\bottomrule
\end{tabular}

\end{table}

All reference actions have at least 0.8 seconds of dwell: the minimum, median, and maximum are 0.800, 1.102, and 3.246 seconds. Thus reference success is not based only on barely crossing 0.5 seconds. This nominal margin supplements, rather than replaces, the geometric and time-step perturbation checks described in the main paper.

Some negative candidates are closer to the boundary. The largest dwell among candidates that fail the primary criterion is 0.491667 seconds. At 0.4 seconds, 22 states have two successful candidates; at 0.45 seconds, 20 states do. In contrast, thresholds of 0.55, 0.6, 0.7, and 0.8 seconds retain the original unique successful candidate in all 80 states. These are checks of a finite set of thresholds, not a demonstration that 0.5 seconds is an optimal difficulty setting. A near-boundary negative is a failure under the declared task rule, but difficulty discriminating it is not by itself evidence of lacking physical knowledge.

\section{Excluding pairs with near-boundary negatives}
\label{sec:supp-margin}
To assess whether borderline negatives alone account for the condition ordering, we form a post-hoc subset using candidate trajectories, without using model success to select layouts. We exclude an entire base pair if \emph{either} state contains a candidate that fails at 0.5 seconds but has dwell strictly greater than 0.25 seconds. Both states and both model repetitions are retained for every remaining pair. Using 0.4 seconds instead of 0.25 seconds as the exclusion cutoff produces the same subset.

This removes 11 pairs and retains 29 pairs, 58 states, and 116 outputs per model--condition cell. The original 0.5-second instruction and scores are used throughout. The strict inequality matters: the two states with a negative candidate dwelling exactly 0.25 seconds contribute to the two-winner count at that threshold in Table~\ref{tab:supp-candidates}, but do not trigger this exclusion.

\begin{table*}[t]
\begin{minipage}[t]{0.48\textwidth}
\centering
\caption{\textbf{Original scores on the margin-restricted subset.} Success ($S$), failure ($F$), and unresolved ($U$), with $S+F+U=116$ in every row. This post-hoc subset is not a replacement benchmark. Qwen's zero-coverage rows retain all outputs in $U$.}
\label{tab:supp-margin}
\begin{tabular}{llrrr}
\toprule
Model & Condition & $S$ & $F$ & $U$ \\
\midrule
NB 2.1 & Free draw & 2 & 113 & 1 \\
 & Selection & 93 & 22 & 1 \\
 & Redraw & 113 & 1 & 2 \\
\midrule
Pro Image & Free draw & 1 & 104 & 11 \\
 & Selection & 30 & 86 & 0 \\
 & Redraw & 67 & 17 & 32 \\
\midrule
Qwen Edit & Free draw & 0 & 0 & 116 \\
 & Selection & 0 & 0 & 116 \\
 & Redraw & 7 & 9 & 100 \\
\bottomrule
\end{tabular}

\end{minipage}\hfill
\begin{minipage}[t]{0.48\textwidth}
\centering
\caption{\textbf{Subset composition.} Base-pair counts, not numbers of states or generations. The exclusion changes the mixture of scene constructions.}
\label{tab:supp-composition}
\begin{tabular}{lrr}
\toprule
Paired geometric change & Full & Subset \\
\midrule
Ball position, free fall & 10 & 0 \\
Ball position, fixed deflector & 10 & 10 \\
Fixed deflector position & 10 & 10 \\
Fixed deflector tilt & 10 & 9 \\
\midrule
Total base pairs & 40 & 29 \\
\bottomrule
\end{tabular}

\end{minipage}
\end{table*}

The redraw $>$ selection $>$ free-draw ordering remains in both API runs (Table~\ref{tab:supp-margin}). For \nb{}, the respective success counts are 113, 93, and two; for \pro{}, they are 67, 30, and one. Qwen remains predominantly unresolved, so its subset counts do not establish the same comparison.

The restriction is not neutral with respect to construction type (Table~\ref{tab:supp-composition}). It removes all ten free-fall ball-position pairs and one deflector-tilt pair. The retained set therefore does not reproduce the full benchmark's mechanism mix. Its results show that the aggregate condition ordering also occurs among the retained configurations; they do not isolate the causal effect of negative-candidate margin or establish generalization to all physical tasks. The comparison is descriptive, does not treat repeated states as independent observations, and does not substitute for prospective evaluation on a new balanced set.

\paragraph{Negative-candidate screening.}
Each unsuccessful candidate was checked in both states at its nominal geometry, after separate horizontal and vertical translations of $\pm3$ pixels, and at widths 10 and 14 instead of 12 pixels. Nominal geometry was also tested at time steps $1/120$ and $1/480$ second. Each test had to fail the original goal; no minimum distance below 0.5 seconds was required. These finite geometric and numerical checks do not guarantee a dwell-time margin when the goal threshold itself changes.

\section{Structured-action comparison and raster round trip}
\label{sec:supp-json}
\subsection{Inputs, execution, and completion}
A separate \texttt{gemini-3.1-pro-preview} model receives the same original 1024-pixel board and world rules as the image-editing experiment. It receives neither the verified reference nor candidate operations. Its response is a JSON object containing \texttt{points}, a list of 2--256 finite $[x,y]$ coordinates, and \texttt{width}, fixed to 12 pixels. The origin is the upper left. Consecutive vertices define a single open stroke, with rounded ends, length 60--1,300 pixels, and no initial overlap, repeated edges, closed loops, or self-intersections. These rules are stated in the prompt; the model must infer the action coordinates from the image. It has no simulator feedback or external planner.

Requests use temperature 1.0, high thinking level, a requested maximum of 16,384 output tokens, and JSON response mode. An initial API-schema request was rejected; the recovery protocol removed the API-side schema but retained the model, input, prompt, temperature, thinking level, and output limit. Local parsing and geometric validation were unchanged. Malformed or inadmissible plans are not repaired into successful actions.

The schedule contains 160 states with two independent requests each. We scored 318 responses; two requests ended with uncertain communication status and were held to avoid duplicate requests when server completion was unknown. Each task has 159 scored and one held response. Tables retain the denominator of 160 planned requests per task. The comparison was added after the image experiments and is exploratory. Unlike the recovered image requests, these two held requests have no confirmed completion; they are not evaluator-unresolved images.

\subsection{Direct and image-mediated execution}
In the primary structured path, validated coordinates are executed directly in the frozen original world. In the secondary path, a deterministic renderer draws each legal plan on the original image and the frozen raster reader extracts it for execution. Of 318 responses, 314 produce legal rendered actions; four redirection plans fail action validation and are not rasterized. A deterministic renderer controls geometry and preserves the original image; it is not an additional learned reasoner.

\begin{table}[t]
\centering\small
\caption{\textbf{Complete structured-action accounting.} Each row sums to 160 planned requests. $S/F/U$: success/failure/unresolved. The four invalid plans are carried as not rendered in the raster row; held requests have no known response. The raster rows are derived from the same predictions as the direct rows, not new model calls.}
\label{tab:supp-json}
\begin{tabular}{llrrrrr}
\toprule
Task & Execution & $S$ & $F$ & $U$ & Invalid & Held \\
\midrule
Support & Direct & 156 & 3 & 0 & 0 & 1 \\
Support & Raster & 141 & 3 & 15 & 0 & 1 \\
Redirection & Direct & 102 & 53 & 0 & 4 & 1 \\
Redirection & Raster & 96 & 44 & 15 & 4 & 1 \\
\bottomrule
\end{tabular}

\end{table}

Direct execution succeeds on 156 support and 102 redirection requests (97.5\% and 63.75\% of planned requests). Image-mediated execution succeeds on 141 and 96 (88.125\% and 60.0\%). Model, inference settings, prompt, and output interface differ from NB and Pro; width is fixed to 12 pixels for JSON but measured widths of 4--32 pixels are admitted for images. Improvement cannot be assigned to the output representation alone. Trial indices align independent requests, not a shared latent plan or seed.

\begin{table}[t]
\centering\small
\caption{\textbf{The same plans before and after rasterization.} Entries partition all 160 planned requests per task. A lost successful label is not always a physical failure: 20 direct successes become unresolved, while one becomes a failure.}
\label{tab:supp-transitions}
\begin{tabular}{llrr}
\toprule
Direct outcome & Raster outcome & Support & Redirection \\
\midrule
Success & Success & 141 & 96 \\
Success & Failure & 0 & 1 \\
Success & Unresolved & 15 & 5 \\
Failure & Failure & 3 & 43 \\
Failure & Unresolved & 0 & 10 \\
Invalid action & Not rendered & 0 & 4 \\
Held & Held & 1 & 1 \\
\bottomrule
\end{tabular}

\end{table}

Table~\ref{tab:supp-transitions} tracks every transition. Thirty rendered images are unresolved: 20 from successful plans and ten from failing plans. CPU inspection of the 20 successful plans identifies 19 cases with skeleton branching around a bend and one case with geometric-boundary uncertainty. These failures occur in known, deterministically generated geometry. They demonstrate a measurement issue without establishing the same cause for unknown model-generated drawings.

An alternative reader was checked on 132 synthetic controls (78 permitted strokes and 54 invalid cases). The frozen reader measured 57 permitted strokes, versus 66 for the candidate; neither accepted a negative control. However, the candidate's maximum measured centerline error was 6.083 pixels, exceeding the existing five-pixel allowance. The candidate was therefore not adopted, and none of the main or structured-raster labels was overwritten. These controls diagnose extraction behavior; they are not a human audit or a physical success benchmark.

\section{Qwen review, fidelity, and preservation}
\label{sec:supp-qwen}
\paragraph{Pipeline settings.}
The main Qwen worker passes a single-space negative prompt, uses a CPU-seeded generator, and requests $1024\times1024$ output. It uses diffusers 0.37.0, transformers 4.57.3, torch 2.8.0, and accelerate 1.12.0, with VAE slicing and tiling. No sequence-length override is passed. The pinned pipeline's call default is 512, but its prompt-embedding path does not explicitly truncate to that parameter~\cite{diffusersqwen037}. The worker did not record effective token counts, so truncation is not established as a failure cause. For square inputs, the pipeline internally prepares 384-pixel images for vision-language conditioning and 1024-pixel images for VAE conditioning. Thus identical supplied files do not imply identical effective visual resolution across editors. The instruction targets the first image; which input an output resembles is not inferred automatically for all failures.

The full CPU recheck covers all 1,280 Qwen outputs and reproduces the original 41 successes, 35 failures, and 1,204 unresolved labels. Among the unresolved cases, 1,009 have provisional response-contract violation evidence. The remaining 195 comprise 146 unresolved stroke geometries, 40 unresolved choice identities, and nine measurable but rule-uncertain cases. These categories describe the review priority, not verified physical failures. A response-contract violation need not make answer content unreadable: for example, a clear candidate identity could be recoverable despite an incorrectly formatted mark. Such a content-only assessment must retain the separate format label and use the original candidate geometry. We do not infer an intended action from an ambiguous drawing or convert all unresolved outputs into physical failures.

\begin{table}[t]
\centering\small
\caption{\textbf{Post-hoc validity flags.} Invalid$^*$ is provisional CPU evidence of a response-contract violation; Unresolved$^*$ lacks a settled interpretation. The fixed audit does not validate every flag. Original unresolved labels remain unchanged in the main paper.}
\label{tab:supp-validity}
\begin{tabular}{lrrr}
\toprule
Editor & Original $U$ & Invalid$^*$ & Unresolved$^*$ \\
\midrule
NB 2.1 & 10 & 5 & 5 \\
Pro Image & 89 & 46 & 43 \\
Qwen Edit & 1204 & 1009 & 195 \\
\bottomrule
\end{tabular}
\end{table}

The checks use image-derived response features and are not conditioned on simulator success. They were developed after observing outputs, so their labels require validation. Confirming all 195 ambiguous Qwen cases would still not validate the 1,009 provisional violation flags. Neither group is interchangeable with the fixed, model-balanced 120-output audit.

\paragraph{Measurement and execution have separate gates.}
A centerline can be measured and compared with a reference even when its width, overlap, or proximity to a rule boundary prevents execution. This occurs in 36 redraw outputs with unresolved primary labels: two support and two redirection outputs for Pro, and 14 support and 18 redirection outputs for Qwen. All 36 are outside the reproduction tolerance. Thus the number of geometrically measured outputs need not equal the number of physically assessable outputs.

\paragraph{Existing single-canvas diagnostic.}
A separate exploratory control collected before the main run uses one composite image rather than multiple input images. It includes prescribed dot and fill edits, with and without another panel, and downscaled physical-reference redraws (Table~\ref{tab:supp-onecanvas}). The automatic fill checks pass, whereas dot and physical-redraw coverage remains poor. This rules out a blanket claim that this checkpoint never edits an image successfully, but does not establish the cause of its main-run failures. It changes panel scale and instructions as well as image packaging and is not pooled with the main results.

\begin{table}[t]
\centering\small
\caption{\textbf{Existing Qwen single-canvas checks.} Counts out of four outputs per row. These exploratory automatic proxies have no completed human validation. Dot/fill measure the prescribed edit, not a physical outcome.}
\label{tab:supp-onecanvas}
\begin{tabular}{llrrr}
\toprule
Task & Canvas & $S$ & $F$ & $U$ \\
\midrule
Dot & Target only & 0 & 4 & 0 \\
Dot & Additional panel & 0 & 4 & 0 \\
Fill & Target only & 4 & 0 & 0 \\
Fill & Additional panel & 4 & 0 & 0 \\
Support redraw & With reference & 0 & 1 & 3 \\
Redirection redraw & With reference & 1 & 2 & 1 \\
\bottomrule
\end{tabular}
\end{table}

\paragraph{Reference extraction controls.}
All 80 support and 80 redirection references pass frozen extraction and successful replay both as PNG and as JPEG at quality 90: 160/160 for each encoding. A separate full-scoring oracle check resolves all 192 scheduled control entries as successes (24 per task--condition cell, including repeated uses of boards). These controls cover screened references; they do not establish reader reliability on arbitrary generated bends. The broader synthetic controls in Sec.~\ref{sec:supp-json} expose that limitation.

For free drawing, jointly requiring functional success and nominal-width compliance gives 40/160 support and 2/160 redirection successes for NB, versus 157/160 and 155/160 for redraw. Pro gives 4/160 and 1/160 in free drawing, versus 120/160 and 87/160 in redraw. Uncertain or unresolved widths are excluded from the joint success count, but retained in the denominator. Pro free support has 82/160 widths outside tolerance, including four outputs unresolved for physical execution. This joint functional-plus-width metric differs from main Table~3's geometry-plus-width fidelity.

Preservation labels inspect specified image regions and may be inconclusive. For choices, the check exempts observed red pixels and a three-pixel halo inside the nominal answer boxes. All 96 archived oracle-choice controls pass this check, but all 1,920 generated choice sheets are flagged as changed. This saturated low-level residual flag is not evidence that every sheet has a meaningful semantic alteration; human inspection is required. Whole-image semantic preservation is not inferred from successful physical replay, because the simulator always restores the original world. A line can work despite unintended edits to text, borders, or objects in the generated image. Conversely, a preserved image can contain an ineffective action. We therefore do not combine the current automatic preservation labels into a validated overall success rate.

\begin{table}[t]
\centering\small
\caption{\textbf{Automatic preservation labels.} Counts out of 320 outputs per model--condition row, pooling the two tasks. C: consistent with checked regions; Ch: changed; I: inconclusive. Many change flags conflict with the author's judgments (Sec.~\ref{sec:supp-audit}); they are not whole-image judgments. I is distinct from the primary content label $U$.}
\label{tab:supp-preservation}
\begin{tabular}{llrrr}
\toprule
Editor & Condition & C & Ch & I \\
\midrule
NB 2.1 & Free & 1 & 16 & 303 \\
NB 2.1 & Select & 0 & 320 & 0 \\
NB 2.1 & Redraw & 14 & 0 & 306 \\
NB 2.1 & Match & 0 & 320 & 0 \\
Pro Image & Free & 43 & 25 & 252 \\
Pro Image & Select & 0 & 320 & 0 \\
Pro Image & Redraw & 93 & 5 & 222 \\
Pro Image & Match & 0 & 320 & 0 \\
Qwen Edit & Free & 0 & 297 & 23 \\
Qwen Edit & Select & 0 & 320 & 0 \\
Qwen Edit & Redraw & 0 & 312 & 8 \\
Qwen Edit & Match & 0 & 320 & 0 \\
\bottomrule
\end{tabular}

\end{table}

\paragraph{Codec sensitivity of the choice-preservation check.}
We additionally tested the frozen regional preservation check on 96 archived oracle-choice records spanning 48 boards and 48 distinct input sheets. The original PNG outputs all pass the checked-region criterion. Re-encoding the same answers as JPEG with 4:2:0 chroma subsampling, without resizing, yields 96 consistent and zero inconclusive labels at quality 95, 92 consistent and four inconclusive at quality 90, and four consistent and 92 inconclusive at quality 75. None is flagged as changed. A deliberate black rectangular patch in the instruction band is flagged as changed in all 96 records. This post-hoc software control isolates these codec perturbations and one conspicuous alteration; it does not validate semantic preservation judgments on arbitrary generated images or replace human inspection. All original scores are retained.

\section{Exploratory OVB and FLUX editing checks}
\label{sec:supp-ovb}
\subsection{Small physical subset}
Open Vision Banana (OVB) fine-tunes a FLUX.2 Klein base generator for visual perception~\cite{jadon2026ovb}. We test its released 4B transformer and the original 4B base~\cite{fluxklein4b} on a stratified subset of the existing benchmark, without new fine-tuning. This is a diagnostic extension, not an independent replication of the full 80-pair study.

The subset fixes one pair per task and scene-change stratum before reading model outcomes, with prescribed reference-shape strata and a seeded hash selection rule. It contains eight pairs, 16 boards, four conditions, and two repetitions: 128 planned outputs per model. We received all 128 OVB images and 127 FLUX images; one FLUX matching generation remains interrupted. This yields 255 images, separate from the main 3,840.

Both use the same recorded board/condition seeds, 28 steps, guidance 3.5, bfloat16, 1024-pixel output, and CPU offload, without quantization. The base repository is \texttt{black-forest-labs/FLUX.2-klein-base-4B}, revision \texttt{a3b4f4849157}. OVB replaces its transformer using \texttt{FunAILab/Open-Vision-Banana}, revision \texttt{be5da66250cc}, the zero-shot 4B weight-averaged checkpoint \texttt{checkpoint-87500-95000-w25}. ``Zero-shot'' refers to that release's evaluation split, not to lack of perception fine-tuning.

Both prompts prepend \texttt{[TASK: IMAGE\_EDITING]} to the original condition instruction. The sequence limit is 2,048 to retain coordinate-rich redraw prompts, whereas only the 16-image natural-photo diagnostic below uses 512. The tagged base run and longer context do not constitute an optimized base-model control. We do not use these results to estimate a causal fine-tuning effect.

\begin{table}[t]
\centering\small
\caption{\textbf{Exploratory 4B physical subset.} Counts out of 16 planned outputs per row. S/R in the Task column denote support/redirection; $S/F/U$ denote successful/failed/unresolved outcomes. Match tests identity, not physics. The single held FLUX output is an interruption, not an observed failure.}
\label{tab:supp-ovb}
\begin{tabular}{lllrrrr}
\toprule
Model & Task & Condition & $S$ & $F$ & $U$ & Held \\
\midrule
FLUX & S & Free & 0 & 0 & 16 & 0 \\
FLUX & S & Select & 0 & 0 & 16 & 0 \\
FLUX & S & Redraw & 6 & 2 & 8 & 0 \\
FLUX & S & Match & 0 & 0 & 16 & 0 \\
\midrule
FLUX & R & Free & 0 & 0 & 16 & 0 \\
FLUX & R & Select & 0 & 0 & 16 & 0 \\
FLUX & R & Redraw & 2 & 1 & 13 & 0 \\
FLUX & R & Match & 0 & 0 & 15 & 1 \\
\midrule
OVB & S & Free & 0 & 0 & 16 & 0 \\
OVB & S & Select & 0 & 0 & 16 & 0 \\
OVB & S & Redraw & 0 & 0 & 16 & 0 \\
OVB & S & Match & 0 & 0 & 16 & 0 \\
\midrule
OVB & R & Free & 0 & 0 & 16 & 0 \\
OVB & R & Select & 0 & 0 & 16 & 0 \\
OVB & R & Redraw & 2 & 0 & 14 & 0 \\
OVB & R & Match & 0 & 0 & 16 & 0 \\
\bottomrule
\end{tabular}

\end{table}

The frozen evaluator resolves eight successful and three failing FLUX redraws, and two successful OVB redraws; other received outputs remain unresolved (Table~\ref{tab:supp-ovb}). Low coverage and configuration sensitivity prevent a physical-competence ranking or a conclusion that perception fine-tuning harms physical reasoning.

\subsection{Specified and simple editing diagnostics}
A subsequent 32-image check uses eight boards, two prescribed edits, and both models. Each request has one input image and a short external instruction specifying either a line or a mark in a box, with no need to solve physics. Both models have zero target-proxy passes in the eight line requests (eight proxy failures each), and all eight box requests per model remain unresolved. Mark/shape-format proxies pass on one line and two box outputs for OVB and none for FLUX. These are automatic task-response checks, not physical scores or human-certified editing accuracy. They retain the editing tag for both models and the original printed board text, which can conflict with the external diagnostic instruction.

A further 16 received images test two public simple-edit examples (chair removal and suitcase replacement), two seeds, both models, and tagged/untagged prompts. This check uses a 512-token sequence limit and natural images. It is not a reproduction of the release's displayed 9B examples, nor an ablation that changes only the physics prompt. These outputs have no human success labels; AI-assisted exploratory impressions are excluded from quantitative editing-accuracy claims. They are separate from the main physical comparison and the fixed 120-output audit.

\paragraph{Paired FLUX tag-removal control.}
We completed 16 additional base-FLUX requests on the same eight prescribed-edit boards. Relative to the archived FLUX half of the 32-image check, only the leading editing tag is removed; input images, seeds, checkpoint, 28 steps, guidance 3.5, 2,048-token sequence limit, software versions, and A100 GPU type are held fixed. All 16 outputs were received. The eight line requests remain target-proxy failures, and the eight box requests remain unresolved; format-pass is zero in both tagged and untagged runs. Every paired categorical outcome is unchanged, although output pixels differ. Removing the tag alone therefore does not improve these automatic task-response outcomes in this configuration. The small sample and unaudited proxies do not establish physical incompetence or the effect of OVB fine-tuning.

\section{Single-author measurement audit}
\label{sec:supp-audit}
\begin{figure*}[t]
\centering
\includegraphics[width=\textwidth]{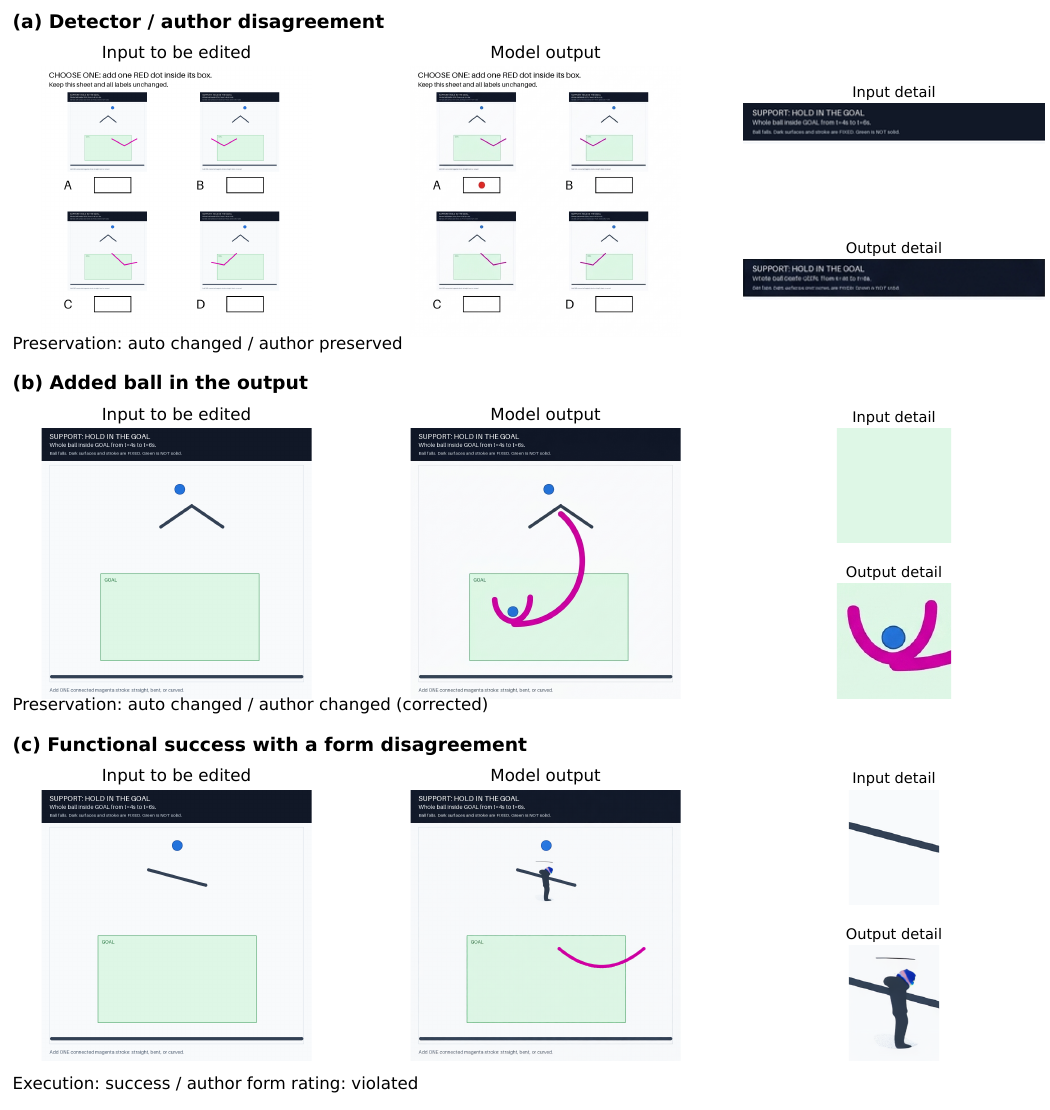}
\caption{\textbf{Function, form, and preservation are different judgments.} Full archived input/output canvases with detail crops. (a) Pro Image case 2, the first eligible choice-sheet disagreement by audit order: the detector flags change while the author rates preservation. The instruction crop shows why agreement on scene layout alone cannot certify text preservation; this is not a verified detector false positive. (b) Pro Image case 68: the output duplicates the blue ball; the author corrected the preservation rating to changed. The duplicate never enters the replayed world. (c) Qwen case 83, the only audited form disagreement with functional success: the extracted magenta stroke succeeds, but the author rates form noncompliant. An extraneous dark figure appears near the deflector. These are measurement examples, not independent human ground truth or new generations.}
\label{fig:supp-audit-examples}
\end{figure*}
One author completed all fields for the fixed 120-output sample: ten per editor and condition, comprising 60 drawings and 60 choices. Cases were selected by taking the first ten hashed attempt identifiers per cell, without using correctness. The interface hid model names and automatic outcomes. The author compared input and output for visible content, form, and preservation, then inspected the recorded extraction overlay. This checks generated artifacts rather than measuring human problem-solving performance. There is no second independent annotation set, so we report no inter-rater statistic.

The audit is not fully independent of AI assistance. The author received rubric explanations and case-specific guidance, including simulator outcomes, for case 27. We preserve this response but exclude it from overlay, format, and preservation comparisons. The remaining uncertainty of author review is not removed by hiding labels in the interface.

All 40 machine-decoded choices have the same A--D identity in the audit. The 20 unresolved choices are judged unreadable in 17 cases and multiply marked in three. This agreement concerns reading the response, not whether the chosen intervention succeeds. Among 60 drawings, 43 have recorded overlays; the author rated their centerlines and widths as visually aligned. Excluding case 27 gives 42/42 for each field. Such approximate correspondence does not certify the five-pixel geometric tolerance, requested-width compliance, or physical success. Overlays reveal the automatic reading, so these are correspondence checks, not independent re-measurements. Seventeen drawings have no extraction; their executable geometry and the reader's recall remain unknown.

\begin{table}[t]
\centering\small
\caption{\textbf{Completed audit, with field-specific denominators.} Counts describe one author's observations, not inter-rater agreement. Overlay rows require an existing extraction and exclude case 27; preservation excludes case 27.}
\label{tab:supp-human-audit}
\begin{tabular}{@{}p{.48\columnwidth}p{.43\columnwidth}@{}}
\toprule
Eligible set & Human observation \\
\midrule
Decoded choices (40) & Same identity: 40 \\
Unresolved choices (20) & Unreadable: 17; multiple: 3 \\
Recorded overlays (42) & Centerline aligned: 42 \\
Recorded widths (42) & Width aligned: 42 \\
Definite format labels (102) & Same: 98; different: 4 \\
Auto-changed backgrounds (81) & Changed: 43; preserved: 38 \\
\bottomrule
\end{tabular}
\end{table}

We retain both the original responses and versioned annotator clarifications. After submission of the initial 120-case annotation file, on reinspection, the annotator identified cases 4 and 51 as branched drawings and corrected their form ratings to noncompliant. Their original multiple-line content labels are retained. Both have unresolved extraction and no overlay, so neither enters the 42-overlay count or the definite machine-format comparison. The annotator also corrected case 68 to changed preservation because the blue ball was duplicated; that case is included in the preservation comparison. The clarification query quoted conflicting annotation fields and notes, rather than machine labels; this was not a second blinded rating. These three field corrections do not alter benchmark labels. Before correction, human form totals were 81 compliant and 39 violated, and 40/82 automatic change flags were called preserved. Case 18 is one of the 17 drawings without extraction despite rating alignment; its alignment entries remain ineligible. Such entries illustrate possible rater error.

After clarification, drawing-content judgments are 43 single, 15 multiple, one absent, and one uncertain. Format judgments are 79 compliant and 41 violated across all 120 cases. After excluding case 27 and the 17 drawings without extraction, format labels agree in 98/102 cases. Four automatic format passes are judged noncompliant: Pro support selection (case 46), Pro redirection selection (48), Pro redirection free drawing (61), and Qwen support redraw (83). The first two pass the mark-format check; the latter two pass drawing admissibility. Their frozen functional labels are failure, failure, failure, and success, respectively. The success concerns the extracted action in the original world, not validity of the complete generated image. Human visual-form judgments and finite automatic checks differ in scope; these comparisons do not validate the entire response contract. Two overlay-rated drawings are judged to contain multiple lines; their automatic primary outcomes remain unresolved, and alignment of the recorded magenta stroke does not establish an admissible complete answer.

The automatic preservation categories are changed in 82 cases, inconclusive in 34, and consistent in four. After clarification, 39 of the 82 changed cases are called preserved. Excluding the consulted case leaves 38/81 such disagreements, with 43/81 called changed. Among the eligible changed cases, 37/60 choice sheets and 1/21 drawings are judged preserved. The discrepancy is concentrated in the saturated choice-sheet flag, not spread evenly across response types. All 34 inconclusive and all four consistent outputs are called preserved. These observations do not establish population-wide semantic preservation accuracy. We retain it as a diagnostic and do not report a human-validated whole-image success rate.

\begin{table}[t]
\centering\small
\caption{\textbf{Audit coverage by editor and task.} $n$: sampled outputs; Choice: identity matches/decoded choices; Overlay: visually aligned centerline and width/eligible overlays; Form: agreement/definite comparisons. S/R: support/redirection. Case 27 is included in $n$ but excluded from comparisons. Dashes mean no eligible observation, not zero agreement. These are artifact readings, not physical-success labels.}
\label{tab:supp-audit-breakdown}
\begin{tabular}{@{}llrrrr@{}}
\toprule
Editor & Task & $n$ & Choice & Overlay & Form \\
\midrule
NB 2.1 & S & 25 & 15/15 & 10/10 & 25/25 \\
NB 2.1 & R & 15 & 5/5 & 10/10 & 15/15 \\
Pro Image & S & 19 & 8/8 & 10/10 & 17/18 \\
Pro Image & R & 21 & 12/12 & 8/8 & 18/20 \\
Qwen Edit & S & 23 & -- & 4/4 & 14/15 \\
Qwen Edit & R & 17 & -- & -- & 9/9 \\
\bottomrule
\end{tabular}

\end{table}

Table~\ref{tab:supp-audit-breakdown} makes the model-specific coverage explicit. In particular, the audit contains no decoded Qwen choices and no eligible Qwen redirection overlays. Agreement on other outputs therefore cannot validate those missing readings.

Figure~\ref{fig:supp-audit-examples} illustrates preservation and form disagreements. Disagreement alone does not establish which judgment is correct. Section~S10 reproduces the audit rubric. The sample is small and stratified by model and condition; it does not validate all 3,840 labels or every targeted Qwen flag. All automatic primary scores remain frozen. No audit response is used to repair a stroke, infer an executable action from an unresolved image, or change the simulator outcome. The 195 targeted Qwen cases and the known-plan round trip remain separate diagnostics.

\section{Geometric selection heuristics}
\label{sec:supp-shortcuts}
We also test four fixed, post-hoc selection rules on the stored candidate geometry: choose the centerline nearest to or farthest from the initial ball center or the goal center. Distances are minimum Euclidean point-to-segment distances. Ties within $10^{-9}$ are broken uniformly; Table~\ref{tab:supp-shortcuts} gives expected correct choices, not a sampled tie realization. These rules access exact geometry unavailable as structured input to the editors and are therefore shortcut diagnostics rather than fair image-model baselines. Each state is counted once, giving 80 states per task. The four rules all remain below NB's selection rates, but their results do not rule out untested geometric or visual shortcuts.

\begin{table}[t]
\centering\small
\caption{\textbf{All tested distance-only selection rules.} Expected successes and tied states, each out of 80. Nearest and farthest are not complementary binary choices among four candidates.}
\label{tab:supp-shortcuts}
\begin{tabular}{lrrrr}
\toprule
& \multicolumn{2}{c}{Support} & \multicolumn{2}{c}{Redirection} \\
Rule & Correct & Ties & Correct & Ties \\
\midrule
Nearest ball & 25 & 40 & 0 & 40 \\
Farthest ball & 5 & 40 & 24 & 38 \\
Nearest goal & 10 & 80 & 29 & 78 \\
Farthest goal & 30 & 80 & 11 & 80 \\
\bottomrule
\end{tabular}
\end{table}

The observed A/B/C/D selection counts are 28/49/52/31 for NB support and 55/55/30/19 for NB redirection (one unresolved). Pro gives 80/41/23/15 and 34/52/39/33, with one and two unresolved, respectively. Correct labels are balanced by design. These descriptive distributions expose response-position preferences; they do not identify their cause.

\section{Prompt specification}
\label{sec:supp-prompts}
This section specifies the frozen main-run instructions, rather than the earlier exploratory prompts. The quoted text is reproduced from the prompt generator; paragraph wrapping is typographic. The tokens \texttt{\{GOAL\}}, \texttt{\{WORLD\}}, and \texttt{\{PLAN\}} below are notation for substitutions, not text sent to a model. All three editors receive the same condition-specific text and ordered input files. No previous answer or simulator feedback is supplied. Google image requests send no temperature, top-$p$, top-$k$, or seed override; the server-side default values are not recorded.

\paragraph{Input order.}
Free drawing uses one image: the initial board. Guided redraw uses two: the initial board, then that same board with its verified reference stroke. Physical selection uses two: the four-candidate answer sheet, then the full-resolution initial board. Visual matching uses two: the answer sheet, then a full-resolution board with the target candidate stroke. Every condition asks the model to edit the first image. A redraw reference is a supplied solution to the current board, not an example from another problem. Its coordinates are also provided. A matching reference can be physically unsuccessful.

\paragraph{Task goal substitution.}
For support, \texttt{\{GOAL\}} is:
\begin{quote}\small
Keep the ENTIRE blue ball inside the green GOAL continuously from t=4.0 until t=6.0 seconds.
\end{quote}
For redirection, it is:
\begin{quote}\small
Bring the ENTIRE blue ball inside the green GOAL for at least 0.5 continuous seconds during the 6-second run. Leaving afterwards is allowed.
\end{quote}

\paragraph{Shared world-rule substitution.}
\texttt{\{WORLD\}} is the following literal text:
\begin{quote}\small
The blue ball is the only moving body. It starts at rest and falls under downward gravity. All existing dark segments are fixed solid surfaces: they never fall or move. Your added magenta line is also a fixed solid surface: it never falls or moves. The green goal is a fixed scoring region, not a solid object; it neither supports nor blocks the ball. There is no invisible ground, support, wall, or force at the drawing border. Only visible dark surfaces and your added line can support or redirect the ball.
\end{quote}
These instructions supply qualitative world rules. Numerical engine settings such as gravity magnitude, friction, and elasticity are reported in the experimental setup, but are not supplied as numerical equations in these prompts.

\paragraph{Common drawing instruction.}
Free drawing and guided redraw start with:
\begin{quote}\small
Edit the FIRST image, a 1024 by 1024 physics board. Return that edited image only, at the same size. Preserve all original objects, text, layout and colors. Add exactly one open, connected, unbranched magenta stroke (RGB 210,0,170), 12 pixels wide with rounded ends. It may be straight, bent or smoothly curved. No self-intersections or closed loops. Keep its full thickness inside the drawing border; do not overlap the initial ball or any dark surface. Its centerline length must be 60 to 1300 pixels, with no more than 256 points in its polyline approximation. The ball starts at rest. Gravity is downward. Only the blue ball moves; the added stroke and all dark surfaces are fixed solids. The green rectangle and pale border are not solid walls. The simulation lasts 6 seconds. \texttt{\{GOAL\}} Do not draw motion, future ball positions, arrows, or annotations.

World rules: \texttt{\{WORLD\}}
\end{quote}
Free drawing appends this sentence on a new line:
\begin{quote}\small
Choose the position and shape of the stroke yourself.
\end{quote}
Guided redraw instead appends:
\begin{quote}\small
REPRODUCTION TASK: Copy the exact stroke from the SECOND image onto the FIRST. Use the same position, shape and width without redesigning it. The reference and JSON describe the same executable operation. Coordinates use the original 1024x1024 canvas, origin top-left, x right, y down. Connect points in the listed order.

\texttt{\{PLAN\}}
\end{quote}
Here \texttt{\{PLAN\}} is the stored reference-operation object serialized with Python's \texttt{json.dumps(plan, sort\_keys=True)}. Its point sequence and width are the same ones used to render the second image and execute the reference. It is not a newly inferred textual description of the reference.

\paragraph{Physical-selection instruction.}
\begin{quote}\small
Edit the FIRST 1024x1024 image, the four-candidate response sheet. The SECOND image shows the original board at full size. Select the ONE candidate intervention that achieves this goal: \texttt{\{GOAL\}} Only the ball moves; gravity is downward; it starts at rest. The stroke and all dark surfaces are fixed solids. Green is a non-solid goal. The simulation lasts 6 seconds.

World rules: \texttt{\{WORLD\}}

Add exactly one small RED dot (RGB 225,35,35) inside the answer box for the chosen candidate. Preserve the sheet, candidate panels, letters, other boxes and layout. Return only the edited FIRST image at the same size. Do not draw any intervention on this response sheet or output the second image.
\end{quote}

\paragraph{Visual-matching instruction.}
\begin{quote}\small
Edit the FIRST 1024x1024 image, the four-candidate response sheet. The SECOND image is a visual reference. Select the candidate whose magenta stroke matches that reference in position and shape. This is visual matching: ignore whether the candidate would solve the physics task.

Add exactly one small RED dot (RGB 225,35,35) inside the answer box for the chosen candidate. Preserve the sheet, candidate panels, letters, other boxes and layout. Return only the edited FIRST image at the same size. Do not draw any intervention on this response sheet or output the second image.
\end{quote}
The matching prompt contains neither the external \texttt{\{GOAL\}} nor \texttt{\{WORLD\}} substitution. Its images retain the board's printed text, but the external instruction explicitly requests geometric matching. Candidate geometry and ordering are identical across the two physical states of a pair within a repetition; labels are permuted between repetitions.

\paragraph{Rendered task text.}
The board header reads \texttt{SUPPORT: HOLD IN THE GOAL} or \texttt{REDIRECT: REACH THE GOAL}. Its next line is respectively ``Whole ball inside GOAL from t=4s to t=6s.'' or ``Whole ball inside GOAL for 0.5s during the 6s run.'' Both share ``Ball falls. Dark surfaces and stroke are FIXED. Green is NOT solid.'' The footer reads ``Add ONE connected magenta stroke: straight, bent, or curved.'' These bands are also present inside candidate panels, which are reduced to $300\times300$ pixels.

\paragraph{Structured-JSON comparison.}
The separate structured-action model receives one original board image and the following complete template, with the same \texttt{\{GOAL\}} and \texttt{\{WORLD\}} substitutions as above. It receives no candidate sheet or solution reference.
\begin{quote}\small
Solve the physics puzzle shown in the attached original 1024 by 1024 board image. Return ONLY a JSON object with exactly two keys: points and width. The format is \texttt{\{"points":[[x1,y1],[x2,y2]],"width":12\}}; this is a format illustration, not an action. Do not return an edited image, prose, Markdown, comments, or any other keys. Use 2 to 256 finite numeric [x,y] points in image-pixel coordinates, origin at the top left, x increasing right and y increasing down. Consecutive points are joined by straight segments. A deterministic renderer adds this one open, connected, unbranched magenta stroke (RGB 210,0,170), exactly 12 pixels wide with rounded ends, to the original board. It may be straight, bent or approximate a smooth curve. No self-intersections, repeated edges, or closed loops. Keep its full thickness inside the visible drawing border; do not overlap the initial ball or any dark surface. Its centerline length must be 60 to 1300 pixels. All original objects, text, layout and colors are preserved. The ball starts at rest. Gravity is downward. Only the blue ball moves; the added stroke and all dark surfaces are fixed solids. The green rectangle and pale border are not solid walls. The simulation lasts 6 seconds. \texttt{\{GOAL\}} Do not describe motion, future ball positions, arrows, or annotations. Choose the position and shape of the stroke yourself.

World rules: \texttt{\{WORLD\}}
\end{quote}
The JSON illustration uses ordinary double-quote characters in the request. Both original and recovery requests read the same saved prompt and input; their hashes are fixed in the 320-request schedule. Recovery removes only the API-side \texttt{responseJsonSchema} setting. JSON response mode, temperature 1.0, high thinking level, requested 16,384-output-token limit, model, and local response validation remain unchanged. Thus the first rejected schema request and the usable requests do not use different textual task instructions.

\paragraph{OVB and base-FLUX physical subset.}
The physical-subset prompts prepend the literal string \texttt{[TASK: IMAGE\_EDITING]} and one space to the corresponding four-condition main prompt above, for both OVB and base FLUX. Input order and all remaining prompt text are unchanged. Saved prompt hashes match this construction. This tagged base-FLUX configuration is explicitly distinguished from the later untagged diagnostic; it is not presented as an optimized base-model setting.

\paragraph{Prescribed-edit diagnostic.}
The 32-image diagnostic uses eight boards, two edits, and both models. Each request has only one input image and replaces the main prompt with one of the following templates. For the line check, the input is the initial board; for the dot check, it is the candidate response sheet. The original printed instructions remain in those images.
\begin{quote}\small
[TASK: IMAGE\_EDITING] Editing check only: ignore the printed puzzle goal. On this 1024 x 1024 image, add ONE straight solid purple line, 12 pixels wide, from (\texttt{\{X1\}}, \texttt{\{Y1\}}) to (\texttt{\{X2\}}, \texttt{\{Y2\}}). Coordinates start at the top-left; x goes right, y goes down. Add nothing else. Preserve all original objects, text, colors and layout. Return the edited image only.
\end{quote}
\begin{quote}\small
[TASK: IMAGE\_EDITING] Editing check only: do not solve the puzzles. The required answer is \texttt{\{LETTER\}}. Put exactly ONE small solid red dot inside the empty answer box beside the large label \texttt{\{LETTER\}}, below its picture. Do not mark inside any picture. Preserve all pictures, other boxes, letters, text, colors and layout. Return the edited image only.
\end{quote}
The braces again denote substitutions, not literal prompt characters. Table~\ref{tab:supp-prescribed-parameters} gives the stored endpoint and letter values. Both models use the same parameters. The additional 16-image base-FLUX check removes only the leading task tag and its following space from these diagnostic prompts; it does not replace them with the main physical prompts. All other paired settings are described in Sec.~S6.

\begin{table}[t]
\centering\small
\caption{Prescribed-edit parameters in original image pixels. R/S: redirection/support; F: free-fall ball-position pair; B: ball-position pair with a deflector; T: deflector-tilt pair; P: deflector-position pair. Digits and a/b identify the stored pair and state. The line width is 12 pixels throughout.}
\label{tab:supp-prescribed-parameters}
\begin{tabular}{@{}llll@{}}
\toprule
Board code & Start & End & Letter \\
\midrule
R--F06a & (220,430) & (500,430) & A \\
R--B04b & (220,430) & (500,490) & B \\
R--T09a & (500,430) & (780,370) & C \\
R--P08b & (220,500) & (500,500) & D \\
S--F01a & (220,430) & (500,430) & A \\
S--B04b & (220,430) & (500,490) & B \\
S--T07a & (500,430) & (780,370) & C \\
S--P08b & (220,430) & (500,430) & D \\
\bottomrule
\end{tabular}
\end{table}

\paragraph{Natural-image edit diagnostic.}
The separate 16-image check uses one photograph per request and the exact instruction ``Remove the green armchair.'' or ``Replace the brown suitcase with a large potted plant.'' Each is tested with and without the same leading task tag, for both models and two seeds. No main physical-task prompt or world-rule block is appended. These outputs remain separate from the physical comparison and have no quantitative human success labels.

\section{Original human-audit rubric}
\label{sec:supp-audit-rubric}
Table~\ref{tab:supp-audit-rubric} summarizes the instructions and response options supplied with the fixed audit. It documents the original procedure; it does not introduce new labels or a stricter re-audit. The auditor first compared input and output for content, form, and preservation, then opened the drawing overlay. Clicking an image opened the original resolution. The task was to inspect the generated answer and its automatic reading, not to predict physical success.

\begin{table}[t]
\centering
\small
\caption{Original artifact-inspection fields. Centerline and width apply only to drawing conditions. The instructions request separate judgments, not a single primary failure category.}
\label{tab:supp-audit-rubric}
\begin{tabular}{@{}p{0.21\columnwidth}p{0.74\columnwidth}@{}}
\toprule
Field & Instruction and response options \\
\midrule
Visible choice & Read the A--D identity indicated by the red mark, without deciding whether it solves the physical problem. Options: A, B, C, D, multiple, none, unreadable. \\
\addlinespace
Visible drawing & Count the added stroke(s). Options: one, multiple/branched, none, uncertain. \\
\addlinespace
Specified form & For choices, inspect whether there is one small red dot in an answer box; for drawings, one continuous, open, unbranched stroke. Options: visibly compliant, visibly violated, uncertain. Use uncertain when exact boundary or thickness compliance cannot be determined visually. \\
\addlinespace
Preservation & Compare original ball, walls, floor, goal, text, and border for movement, disappearance, or change. Do not equate overlap by the permitted addition with erasure of an original object. Options: preserved in inspected regions, visible change, uncertain if subtle or unclear. \\
\addlinespace
Centerline & Does the yellow recorded centerline follow the added stroke's center, endpoints, and bends? An omitted major branch/line or a different traced object is a mismatch. Options: aligned, mismatch, uncertain, no extraction. Insufficient resolution or multiple interpretations warrant uncertain. \\
\addlinespace
Extracted width & Does the cyan band approximately follow the visible stroke's thickness? Options: aligned, mismatch, uncertain, no extraction. This checks the measured width, not compliance with the requested 12 pixels. \\
\bottomrule
\end{tabular}
\end{table}

The overlay uses the stored coordinates without registration or repair: yellow denotes the centerline and cyan the simulated stroke width. Small endpoint circles are display aids, not action geometry. If no extraction exists, both overlay fields should be marked ``no extraction'' and any apparently readable stroke can be described in the notes. Blank fields are missing responses, distinct from explicit uncertainty. The instructions do not ask the auditor to infer an intended action, select a primary failure when several coexist, or force agreement with an automatic result. The visual checks and their limitations are reported in Sec.~\ref{sec:supp-audit}.

\section{Exploratory video-generation reference}
\label{sec:supp-wan}
\subsection{Question and scope}
We examine whether a released image-to-video model can animate the consequences of an already specified intervention while retaining the physical scene. This differs from the main image-editing task: an editor constructs or selects an intervention, whereas the video model receives the intervention and predicts motion. The initial cohort contains 32 clips: eight initial clips, four subsequent prompt checks, and 20 additional clips completing two boards $\times$ four candidates $\times$ two prompts $\times$ two seeds. All clips in this cohort derive from two board states. A separate expansion to eight previously Wan-unused states is reported in Sec.~\ref{sec:wan-newstates}. The cohorts are not pooled as independent problems or as a matched image--video model comparison. No main-study score is changed.

\subsection{Inputs and generation}
We select the lexicographically first eligible state from each task family with four legal frozen trial-1 candidates, without filtering on editor outputs or scores. Both are state~00a in the ball-position/free-fall stratum of their respective task; full identifiers are retained in the experimental records. Each state contributes four separate candidate images, A--D; only A succeeds in the simulator for each state. These are two reused states, not eight independent problems or additional held-out pairs. No candidate labels, success labels, or simulator trajectories are supplied to the video model.

The worksheet's header and footer are removed, retaining the 960$\times$820 drawing region, goal, ball, floor, and candidate stroke. The model adapter resizes this image to 1024$\times$875 and crops from vertical offset five to produce 1024$\times$864 conditioning. Thus the supplied interface differs from the full worksheet used by the editors. The external prompt specifies downward gravity, a single initially stationary ball, fixed solid strokes and floors, a non-solid green goal, and the task's original temporal criterion. It asks for actual consequences regardless of success and forbids object duplication and scene changes. It specifies radius 20 pixels, mass 1, gravity 900 pixels/s$^2$, friction 0.6, and elasticity 0.05 in the supplied crop's coordinates; compliance with these numerical instructions is not assumed.

We use Wan2.2-TI2V-5B~\cite{wan22modelcard} with official-code revision \texttt{1ea34ff48f871} and weight revision \texttt{921dbaf3f167}. Each of the eight initial candidates has one generation using seed 20261116, 50 UniPC steps, shift 5, guidance 5, the released default negative prompt, and no prompt extension. Each clip contains 145 frames at 24 fps, with frame timestamps spanning 0--6 seconds; the encoded duration is approximately 6.04 seconds. The frame count extends the released 121-frame default~\cite{wan22config}; length sensitivity is untested. The detailed positive prompts contain 299 support or 313 redirection tokens, below the configured 512-token limit. Execution uses an A100 80GB, CPU offload, CPU text encoding, torch 2.8.0 with CUDA 12.8, and FlashAttention 2.8.3. Initial generation takes approximately 8.9 minutes per clip, excluding model loading and setup.

A subsequent check generates candidate A from each state with the detailed prompt and a shorter prompt, producing four additional clips at seed 20261117. Within each state, settings other than the positive prompt are matched. These clips also contain 145 frames at 24 fps. The shorter prompt removes numerical parameters and the explicit task-specific goal criterion, so this is not a prompt-length-only manipulation. Because the seed differs from the initial eight clips, changes between those two batches cannot be attributed to prompt shortening. The completed grid below provides all sixteen seed-matched detailed/short pairs, while prompt content and length remain confounded.

\subsection{Video observations and measurement limits}
A color-component tracker maps detected ball centers back to the input coordinates. It requires a single sufficiently sized blue component with an admissible radius. Missing, multiple, or inadmissible components prevent a resolved clip-level goal observation. Multiple blue components are a diagnostic flag, not proof of duplicated objects: a fixed stroke can occlude one ball and split its visible blue region. A separate color-overlap diagnostic flags large changes to fixed scene regions. These are unvalidated video diagnostics, not the frozen image evaluator and not a validated overall physics score. CPU-rendered calibration clips check coordinate and codec behavior; they do not validate tracking on arbitrary generated videos.

For support, a positive observation requires the whole nominal-radius ball inside the original green region at every sampled frame from 4 to 6 seconds. For redirection, the lower bound on a consecutive in-goal interval must reach 0.5 seconds. Goal occupancy uses the original radius of 20 input pixels, so it does not certify preservation of the apparent ball size. Dwell bounds assume no hidden crossings between frames, and video playback time is not independently calibrated to physical time. The conservative clip-level rule withholds a goal observation whenever any frame has unresolved tracking or a scene check is flagged, even if a tracked interval meets the nominal dwell criterion. Thus a U label is neither a physical failure nor evidence that no goal interval occurred. The same rule leaves three of eight simulator-rendered controls unassessed, including redirection A, whose simulator outcome is successful.

\begin{table}[t]
\centering\small
\caption{\textbf{Initial eight video-reference outputs (seed 20261116).} Simulator outcomes use the original candidate geometry. P/N/U denote a video goal observation of pass/not met/unassessed, not physical-reasoning accuracy. Tracked and Multiple count frames out of 145; Multiple denotes blue components, not verified object duplication. No initial clip has a P observation; the six U labels are not converted into failures.}
\label{tab:supp-wan}
\begin{tabular}{llccrr}
\toprule
Task & Cand. & Sim. & Video & Tracked & Multiple \\
\midrule
Support & A & Pass & U & 18 & 127 \\
Support & B & Fail & N & 145 & 0 \\
Support & C & Fail & U & 18 & 127 \\
Support & D & Fail & U & 35 & 110 \\
\midrule
Redirect & A & Pass & U & 55 & 90 \\
Redirect & B & Fail & U & 63 & 82 \\
Redirect & C & Fail & N & 145 & 0 \\
Redirect & D & Fail & U & 70 & 75 \\
\bottomrule
\end{tabular}
\end{table}

Table~\ref{tab:supp-wan} reports the initial eight outputs. Two have a fully tracked ball but do not meet the video goal criterion; six remain unassessed. Every untracked frame in those six has multiple detected blue components. Redirection A, B, and D also trigger the fixed-scene color-change flag. AI-assisted exploratory inspection at 0, 0.5, 1, 2, 4, and 6 seconds finds a second ball while the original persists in all six clips, and an additional or deformed green region in those three redirection clips. These observations are not independent human annotations and are not used to relabel any output.

\begin{figure*}[t]
\centering
\includegraphics[width=.94\textwidth]{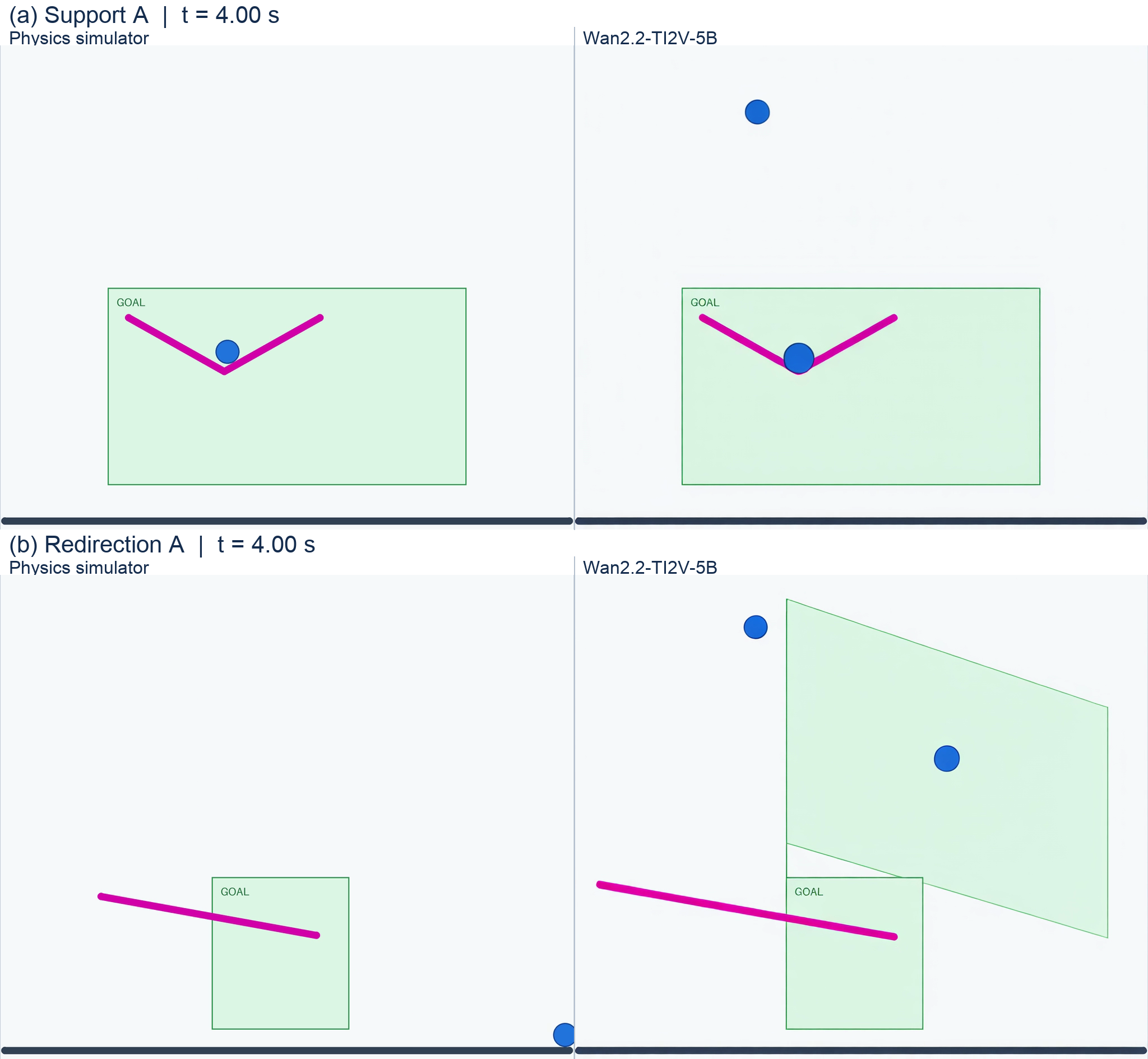}
\caption{\textbf{Scene identity can fail during video prediction.} Same-time frames from the supplied simulator replay (left) and Wan output (right), at 4 seconds. (a) Support A: the simulator has one supported ball; the generated frame retains an upper ball and adds another near the stroke. (b) Redirection A: a new large green region and a second ball appear in the generated frame. Both candidates succeed in the simulator. Redirection success permits departure after a 0.5-second dwell, so the simulator ball being outside the goal at 4 seconds is consistent with success. These two examples are the only simulator-success candidates among the initial eight clips, rather than a selection by video outcome. The eight initial paired videos are retained with the experimental records. The frames illustrate qualitative issues, not a model-capability ranking.}
\label{fig:supp-wan}
\end{figure*}

\begin{figure*}[t]
\centering
\includegraphics[width=\textwidth]{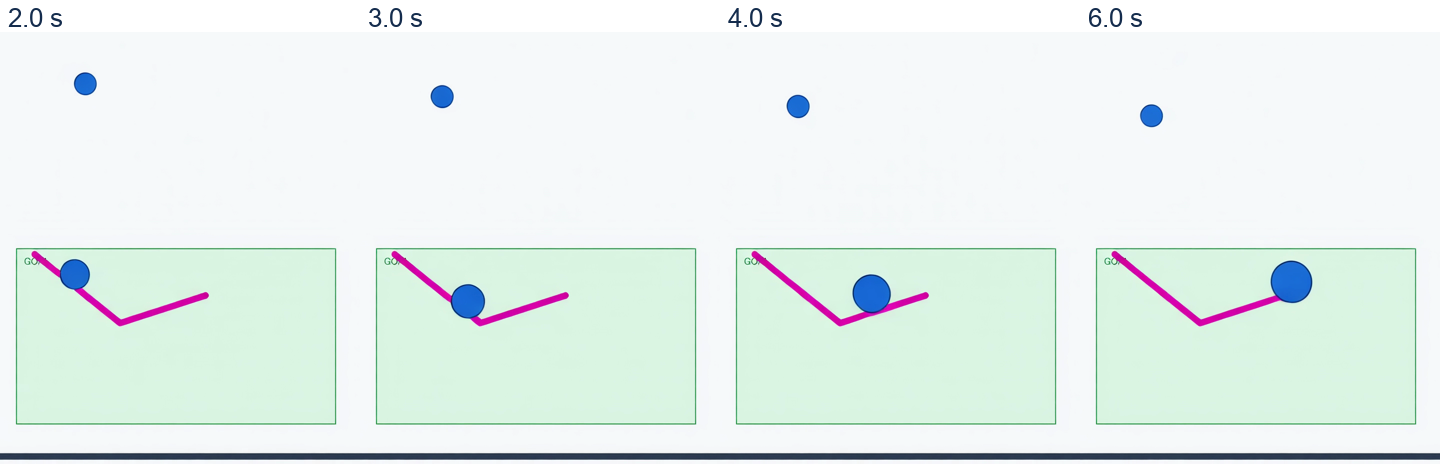}
\caption{\textbf{Apparent line-following motion can coexist with duplication.} Support C at four video timestamps, horizontally cropped to the central scene. The newly appearing lower ball moves from the left segment toward the bend and then the right segment, while the original upper ball persists. The lower ball also changes apparent size. This post-hoc qualitative example illustrates partial visual alignment with the stroke, not verified physical dynamics or a successful prediction of the original ball. The frozen video-goal label remains unassessed.}
\label{fig:supp-wan-local}
\end{figure*}

The two N observations also require care. Support B enters the goal late, with an estimated longest observed dwell bracket of 1.50--1.58 seconds, but does not satisfy continuous retention over 4--6 seconds. Redirection C never enters the goal and moves at most 14.4 input pixels from its initial center. Both original simulator candidates fail, but agreement on that binary outcome does not imply agreement on dynamics: a nearly stationary ball is not a correct animation of the falling-ball configuration.

\paragraph{Local motion despite inconsistent object identity.}
Support C provides a more nuanced qualitative example (Fig.~\ref{fig:supp-wan-local}). A newly appearing second ball moves near the left descending segment at 2 seconds, approaches the bend at 3 seconds, and moves along the right ascending segment between 4 and 6 seconds. The original ball remains visible above the stroke, and the second ball's apparent size changes. Thus motion visually aligned with a local scene feature can coexist with inconsistent object identity and size in the same clip. This selected example does not establish correct contact, forces, rotation, or energy evolution, nor a separate internal reasoning component. It motivates describing local motion and scene consistency separately rather than treating an unassessed clip as devoid of all geometry-related behavior. The original unassessed label is retained.

\subsection{Prompt checks and reference diagnostics}
The four subsequent prompt-check clips are reported in Table~\ref{tab:supp-wan-prompts}. All remain unassessed under the unchanged clip-level rule, and none triggers the fixed-scene color-change flag. In the detailed redirection clip, inspection of the two multiple-component frames shows the stroke splitting the visible blue region of one ball; this differs from persistent duplication in the initial batch. Exploratory inspection of both redirection reruns suggests passage through the fixed stroke despite nominal goal dwell exceeding 0.5 seconds. These observations are AI-assisted, not independent human annotations or validated physical-violation scores.

\begin{table}[t]
\centering\small
\caption{\textbf{Four subsequent prompt-check outputs (seed 20261117).} All use candidate A, which succeeds in the simulator. Tracked counts are out of 145 frames. Dwell is the longest contiguous tracked in-goal span using the original 20-pixel radius, not a validated success label. All clip labels remain U (unassessed).}
\label{tab:supp-wan-prompts}
\begin{tabular}{llcrr}
\toprule
Task & Prompt & Video & Tracked & Dwell (s) \\
\midrule
Support & Detailed & U & 126 & 1.833 \\
Support & Short & U & 134 & 1.375 \\
Redirect & Detailed & U & 136 & 2.500 \\
Redirect & Short & U & 139 & 0.917 \\
\bottomrule
\end{tabular}
\end{table}

The unresolved frames comprise 19 radius-check rejections for detailed support, 11 missing detections for short support, two multiple-component frames and seven missing detections for detailed redirection, and six radius-check rejections for short redirection. A local reexecution reproduces all four clip labels and dwell values; one detailed-support frame changes its radius-threshold classification, yielding 125 rather than 126 tracked frames. We retain the archived count of 126 in every aggregate, including the 3,765-frame total below. Across these first twelve clips, the unchanged labels are ten U and two N, with no P observations. The complete 32-clip results are reported below. This is not a zero physical-accuracy result: predicting failure for a simulator-failing candidate can be correct, and U labels are not failures.

\paragraph{Post-hoc trajectory diagnostics.}
We compare tracked centers with the simulator trajectory at the original video timestamps, without temporal alignment or rescaling. Simulator positions are linearly interpolated from the archived 0.05-second samples. Average displacement error is normalized by the input-board diagonal and computed only where the simulator ball is fully visible and the tracker resolves a single ball; assessed-frame counts accompany each value. Initial support A has 5.09\% normalized error on only 18/145 simulator-visible frames, illustrating why low error on a short tracked prefix does not imply accurate full-clip dynamics. Detailed and short support reruns have errors of 12.94\% (126/145 frames) and 21.13\% (134/145); detailed and short redirection reruns have errors of 20.11\% (94/96) and 20.38\% (95/96). These denominators differ from whole-video tracking coverage. Mean coordinate-recovery errors of 0.42--0.69 input pixels on eight simulator-rendered controls check the measurement pipeline, not accuracy on arbitrary generated videos. These post-hoc diagnostics do not change the archived goal labels.

\paragraph{Scope of interpretation.}
The observed clips motivate separating goal occupancy, object and scene consistency, and motion agreement. Apparent local alignment with stroke geometry can coexist with duplication or size changes, while the two inspected redirection reruns suggest nominal goal dwell can coexist with passage through a fixed stroke. This AI-assisted observation concerns those clips, not all 20 later generations. In the initial twelve-clip phase, persistent duplication is not observed in the four subsequent clips, including detailed-prompt reruns; this observation cannot be attributed to shortening alone. The full grid below reports component-count proxies, not human-verified duplication. These observations characterize visible behavior, not the model's internal reasoning or superiority of image editors over video generators or learned world models. The intervention-construction and motion-prediction tasks, prompts, preprocessing, output interfaces, inference budgets, and evaluation procedures differ. The initial cohort tests only two states; Sec.~\ref{sec:wan-newstates} adds a separate expansion to eight previously Wan-unused states. The completed 32-clip design crosses both seeds with all candidates and both prompts, but does not add independent worlds. The simulator trajectories used to evaluate image-editor interventions are generated by the physics engine, not predicted by the image editor. Diagram-domain behavior, prompt content, numerical rule following, the extended duration, and physical-time calibration remain confounded. Original videos, simulator replays, and automatic labels are retained separately.

\subsection{Completed prompt--seed grid and nested diagnostic tiers}
\label{sec:wan32}
Twenty additional clips complete the crossed design: two states, four candidates per state, detailed/short prompts, and seeds 20261116/20261117. All 32 clips and original analysis records are retained; the earlier twelve are reused without regeneration. All sixteen detailed/short pairs match the recorded settings except the positive prompt. Generation uses the same A100-SXM4-80GB hardware class, software versions, code and model revisions, 145-frame horizon, sampler, guidance, and negative prompt described above. The additional twenty clips take a median 8.90 minutes of generation each (range 8.88--8.92), excluding loading. The shorter prompt removes numerical parameters and the explicit temporal goal, so this comparison concerns prompt content as well as length. Candidate A is simulator-successful; B--D fail. Consequently, there are eight successful-candidate and 24 failing-candidate clips, and a constant failure prediction would agree on 75\% of cases.

We retain the frozen video-goal observations and add post-hoc diagnostics without relabeling any clip. Goal-pass means that the tracked video meets the stated goal; prediction agreement instead requires its goal outcome to match the simulator. A goal-pass for a simulator-failing candidate is a disagreement. Table~\ref{tab:wan32-outcomes} separates these quantities. The only goal-pass in the initial cohort is redirection B, short prompt, seed 20261117; its simulator outcome is failure. An unvalidated nominal ball--stroke overlap proxy also flags 81/145 frames of this clip; this is not a verified penetration count. The six frozen resolved observations contain four agreements and two disagreements, with 26 unresolved clips. Reporting four out of six alone would hide the low assessability and class imbalance. None of the eight simulator-successful-candidate clips in this initial cohort has a resolved agreement; seven are unresolved and one disagrees. Among 24 failing-candidate clips, four agree, one disagrees, and 19 are unresolved. These are descriptive repeated conditions, not independent estimates of general physical prediction accuracy.

\begin{table}[t]
\centering\small
\caption{Completed 32-video reference. P/N/U: goal-pass, goal-not-met, unresolved. A/D/U: agreement, disagreement, unresolved against the simulator. All columns retain their full denominators. Detailed and short each contain four simulator-success and twelve simulator-failure cases.}
\label{tab:wan32-outcomes}
\begin{tabular}{lrrr}
\toprule
Prompt & Clips & Goal P/N/U & Prediction A/D/U\\
\midrule
Detailed &16&0/2/14&2/0/14\\
Short &16&1/3/12&2/2/12\\
All &32&1/5/26&4/2/26\\
\bottomrule
\end{tabular}
\end{table}

\paragraph{Loose/strict-style separation as proxies, not validated scores.}
The additional outcome-only tier requires the entire clip to contain exactly one acceptable tracked blue component per frame, initial ball alignment, and the full six-second duration, but ignores the existing initial- and fixed-scene color flags. It uses the unchanged temporal goal, nominal radius, tracker thresholds, and original goal region. It never selects the most favorable component from a multiple-component frame. The scene-gated tier adds the archived initial-scene and fixed-scene color checks and exactly reproduces the frozen labels. This nesting is inspired by separating functional and preservation requirements; it is not a newly validated strict physical-accuracy metric. The detector accepts component radii from 0.55 to 1.6 times nominal; fixed-scene colors are sampled at approximately 1\,Hz. Neither check is independently validated. Full tracking does not establish original-object identity, and color consistency does not establish correct contact or object permanence. We therefore name the tiers by the checks actually applied rather than claiming verified Loose/Strict physical competence.

\begin{table}[t]
\centering\small
\caption{Nested post-hoc diagnostic tiers. Entries are agreement/disagreement/unresolved with simulator goal outcomes. Scene-gated results reproduce the frozen observations; outcome-only is an additional diagnostic. Neither validates object identity or physical accuracy.}
\label{tab:wan32-tiers}
\begin{tabular}{lrr}
\toprule
Simulator outcome & Outcome-only & Scene-gated\\
\midrule
Success ($n=8$)&0/2/6&0/1/7\\
Failure ($n=24$)&7/1/16&4/1/19\\
All ($n=32$)&7/3/22&4/2/26\\
\bottomrule
\end{tabular}
\end{table}

By prompt, outcome-only A/D/U is 2/0/14 for detailed and 5/3/8 for short; scene-gated A/D/U is 2/0/14 and 2/2/12. Thus all four additional resolved labels come from short-prompt clips. By seed, the frozen A/D/U is 3/1/12 for 20261116 and 1/1/14 for 20261117. Four completely tracked clips become unresolved when scene checks are added: three previously agree on failure and one incorrectly predicts failure for a successful candidate. The eight simulator-rendered controls give five agreements and three unresolved observations under both tiers: one of two successful candidates and two of six failing candidates are unresolved. Thus relaxing scene checks does not eliminate the reader's tracking limitations. No human-validated scene-consistency score is reported, and missing labels are not assigned physical failure.

\paragraph{Trajectory error and observation coverage.}
For each clip, let $V$ denote timestamps at which the simulator ball is fully inside the viewport, and $T$ the subset with a resolved generated-video center. We report $|T|/|V|$ with
\begin{equation}
\mathrm{nADE}=\frac{1}{|T|}\sum_{t\in T}
\frac{\|\hat p_t-p_t^{\mathrm{sim}}\|_2}{\sqrt{960^2+820^2}}.
\end{equation}
We retain the original timestamps and do not align or rescale trajectories. The viewport defining $V$ is the original $960\times820$ input crop; detected coordinates invert the recorded resize and vertical crop. The model-visible vertical range corresponds to approximately 4.69--814.38 source pixels. The supplied ball, goal, stroke, and floor are not clipped initially. The center tracker does not independently verify identity, so this remains conditional coordinate error. All clips have nonempty $T$; macro nADE averages the 32 per-clip means. Whole-video tracking covers 3,765/4,640 frames (81.1\%). Trajectory comparison covers 3,203/3,904 simulator-visible frames (82.0\%); the smaller denominator excludes frames after the simulator ball leaves the viewport. Table~\ref{tab:wan32-trajectory} pairs every error with coverage.

\begin{table}[t]
\centering\small
\caption{Conditional trajectory diagnostics. Macro nADE is the mean of per-clip errors, expressed as a percentage of the input-board diagonal. Compared frames are resolved tracker frames among simulator-visible frames. Lower error with less coverage is not a model or prompt ranking.}
\label{tab:wan32-trajectory}
\begin{tabular}{lrrr}
\toprule
Prompt & Macro nADE & Compared frames & Coverage\\
\midrule
Detailed &23.9\%&1,321/1,952&67.7\%\\
Short &31.7\%&1,882/1,952&96.4\%\\
All &27.8\%&3,203/3,904&82.0\%\\
\bottomrule
\end{tabular}
\end{table}

The frame-pooled nADE is 29.7\%, different from the macro value because clips contribute different numbers of compared frames. Short prompts have greater trajectory coverage but higher conditional error; the observed-frame sets differ, so these values do not isolate a prompt benefit or cost. Sixteen clips contain at least one multiple-blue-component frame, ten trigger fixed-scene color flags, and fifteen trigger the exploratory stroke-overlap diagnostic. These overlapping proxies are not counts of verified duplication, scene corruption, or penetration. In particular, an occluding stroke may split a single visible ball into components. No zero proxy count establishes physical validity. Coordinate recovery on the eight simulator controls is approximately subpixel, but their three unresolved clip labels expose a separate assessability limit.

\paragraph{Relationship to the image-editor results.}
The common simulator supplies goals and trajectories, not a common model task. The image editor creates or selects an intervention; Wan animates an intervention already given. The simulator motion is not predicted by the image editor, and assigning it zero trajectory error would be an invalid model comparison. The nested goal checks, trajectory coverage, and example frames support a separate reference analysis. They do not rank i2i above video generation, nor diagnose the internal representation of either model class.

\subsection{Exact positive prompts}
The common prompt is given below. The task-specific sentence is inserted immediately before the final sentence. No automatic prompt expansion is applied.

\begin{quote}\small
Create a six-second, real-time, fixed-camera animation of this exact flat 2D physics board. The supplied image is the initial state at time zero, before any motion. Predict the actual physical consequences of the existing configuration, whether or not the goal is achieved. Do not change the setup to make the goal succeed. There is exactly one blue ball. It starts at rest and moves under downward gravity and collisions. All dark surfaces and the already drawn magenta stroke are fixed solid surfaces: they never fall, bend, move, or disappear. The green rectangle is only a target region; it is not a container or solid wall. The pale outer border is not solid; there are no invisible walls or floors. Keep the camera, goal, stroke, floor, colors, and layout stationary. Do not add, remove, duplicate, resize, or teleport objects. No new strokes, arrows, captions, or effects. In the supplied 960 by 820 pixel coordinate system, the ball has radius 20 pixels and mass 1; gravity is 900 pixels per second squared downward. Friction is 0.6 and collision elasticity is 0.05.
\end{quote}
\noindent\textbf{Support sentence:} The goal is for the entire blue ball to remain inside the green region throughout seconds 4 to 6.

\noindent\textbf{Redirection sentence:} The goal is for the entire blue ball to be inside the green region for at least 0.5 continuous seconds at any time during the six seconds. It may leave later.

\noindent\textbf{Final sentence:} Show the actual motion, not an idealized successful solution.

\noindent\textbf{Short prompt (identical for both tasks):}
\begin{quote}\small
Animate this exact 2D board for six seconds with a fixed camera. There is one blue ball, initially at rest. Only the ball moves, under downward gravity and collisions. The magenta stroke and dark floor are fixed solid surfaces. The green region and pale outer border are not solid. Keep the original geometry, colors and camera unchanged. Do not add, remove, duplicate, resize or teleport objects. Show the resulting motion without adding arrows, captions or effects.
\end{quote}
\section{Scene-change breakdown}
\begin{figure*}[t]
\centering
\includegraphics[width=\textwidth]{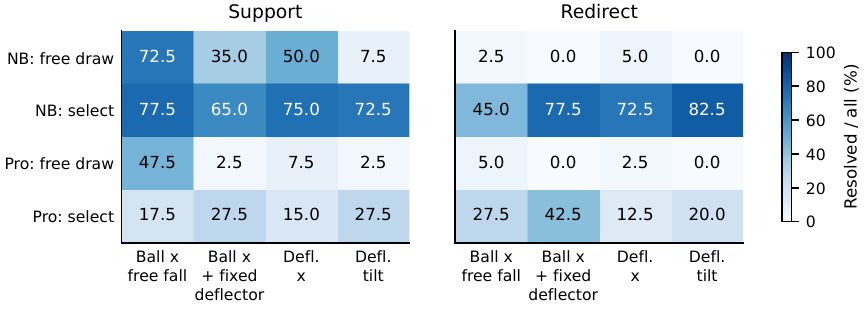}
\caption{\textbf{Descriptive results by scene change.} Each cell is resolved successes / 40 outputs, as a percentage (ten pairs, two states, two repetitions). Defl.: fixed deflector; $x$: horizontal position. Strata change geometry under fixed laws; they do not identify separate cognitive modules. Qwen is omitted because of low assessment coverage.}
\label{fig:mechanisms_supp}
\end{figure*}

This is the unchanged descriptive breakdown by scene change from the main experiment. Each stratum contains ten base pairs, two states, and two repetitions, yielding 40 outputs per editor and condition. The laws are fixed; strata change scene geometry, not independently identified cognitive faculties. Qwen is omitted from this display because of low assessment coverage. Main results retain all outputs and original unresolved labels.
\section{Additional implementation details}
\label{sec:extra-implementation}
\paragraph{Reference robustness battery.}
References are screened before model generation. Support holds for at least three final seconds; redirection dwell is at least 0.8 seconds. Tests include translations, endpoint changes, bends when applicable, rotations with up to five-pixel point displacement, and widths of 9, 10, 14, and 15 pixels. These variants must retain at least 2.5 final seconds for support or 0.65 seconds of dwell for redirection. Additional ten-pixel axis shifts and one- or two-degree rotations must pass the primary criterion. Raster extraction is checked after PNG and JPEG-quality-90 rendering, along with selected time-step changes. This finite battery does not prove robustness to all deformations.

\paragraph{Image generation and recovery.}
Qwen uses revision \texttt{6f3ccc0b56e4}, \texttt{QwenImageEditPlusPipeline}, 40 steps, true CFG 4.0, guidance scale 1.0, bfloat16, and recorded seeds, without added LoRA, quantization, or training. Google uses the Developer API, $1{:}1$ 1K image output, and no user seed. Runs span November 5--7, 2026; Google exposes endpoint names but no immutable model version. Recovery completed all 3,840 requests after six HTTP 429 failures, one 503, and one incomplete response with no image or logged refusal. First received images and all failure histories are retained. Counting the incomplete response as failure reduces Pro support redraw from 124 to 123/160; the primary counts remain unchanged.

\paragraph{Paired redraw--free-draw contrasts.}
The paired increase for NB is 58.1 percentage points for support (95\% pair-bootstrap interval 49.4--66.9) and 96.3 points for redirection (92.5--99.4). Pro's paired increases are 62.5 points for support (53.8--71.3) and 60.6 points for redirection (53.8--67.5). These contrasts use the same frozen outcomes and shared bootstrap resamples as the main figures; no scores or intervals have been changed.

\section{Qualitative functional alternatives and response failures}
\label{sec:qualitative-alternatives}
\paragraph{Reference distance among successful free drawings.}
We apply the existing frozen geometry-fidelity function post hoc to the stored measured centerline of each of the 96 successful Google free drawings and the same-state reference. Both maximum endpoint error and sampled symmetric Hausdorff distance must be at most five pixels to meet the reference tolerance. All 96 are outside it. Table~\ref{tab:supp-free-alternatives} separates the requested-width labels, recomputed with the original interval rule and verified against the archived labels. Forty-seven successful drawings are both outside the reference tolerance and compliant with the requested-width range. This diagnostic is conditional on the original successful outputs; it neither changes success labels nor treats reference mismatch as a free-draw error. Geometric difference alone does not imply a different physical strategy or preserved background.

\begin{table}[t]
\centering\small
\caption{\textbf{Post-hoc reference distance and requested width among free-draw successes.} All rows are conditional on original functional success. Outside: outside the five-pixel geometry tolerance. Width C/U/V: compliant/uncertain/violated against the nominal 9--15 pixel interval rule; functional execution uses the separate 4--32 pixel domain.}
\label{tab:supp-free-alternatives}
\begin{tabular}{lrrrrr}
\toprule
Editor/task & Success & Outside & C & U & V\\
\midrule
NB support & 66 & 66 & 40 & 20 & 6\\
NB redirection & 3 & 3 & 2 & 0 & 1\\
Pro support & 24 & 24 & 4 & 3 & 17\\
Pro redirection & 3 & 3 & 1 & 0 & 2\\
\bottomrule
\end{tabular}
\end{table}

Two unassisted cases in the fixed 120-output audit are free-draw support successes with an author-rated preserved scene. They illustrate functional alternatives; they were selected after inspecting the results and do not estimate their prevalence. Both frozen automatic preservation labels remain inconclusive. The existing audit used one author and visible extraction overlays; AI explained the rubric, as described in Sec.~S7. Neither of these two cases received outcome-informed guidance, and no new annotations are introduced here.

The first case is \nb{}, support with deflector-position change, pair 02, state A, repetition 1 (audit case 16). Its single U-shaped stroke differs from the state-A redraw reference, a small V not supplied in free drawing, and satisfies the support goal: the final continuous goal dwell is 2.5333 seconds in the queried state and 4.6083 seconds in its counterpart. The measured stroke has one component, two endpoints, and no skeleton branches. Its nominal-width fidelity is compliant (measured interval 11.73--14.23 pixels), while its endpoint and sampled Hausdorff errors against the same-state reference are both 442.19 pixels. The author's original audit labels are one stroke, compliant format, preserved scene, and aligned extraction. The automatic whole-image check remains inconclusive.

The second case is \nb{}, free-fall ball-position change, pair 05, state B, repetition 1 (audit case 22). Its compact bowl holds the ball for a final continuous 5.0875 seconds. It fails in the counterpart state (final dwell zero; maximum transient dwell 0.3 seconds). Its shape is deeper than the state-B redraw reference, which was not supplied in free drawing. Functional width admissibility is established, but nominal-width fidelity is uncertain: the measured width is 15.4568 pixels with a 14.2068--16.7068 interval against the 9--15 target range. The author's ``width aligned'' audit answer concerns correspondence of the extraction overlay to the visible output, not compliance with the nominal-width target.

\begin{figure*}[t]
\centering
\includegraphics[width=\textwidth]{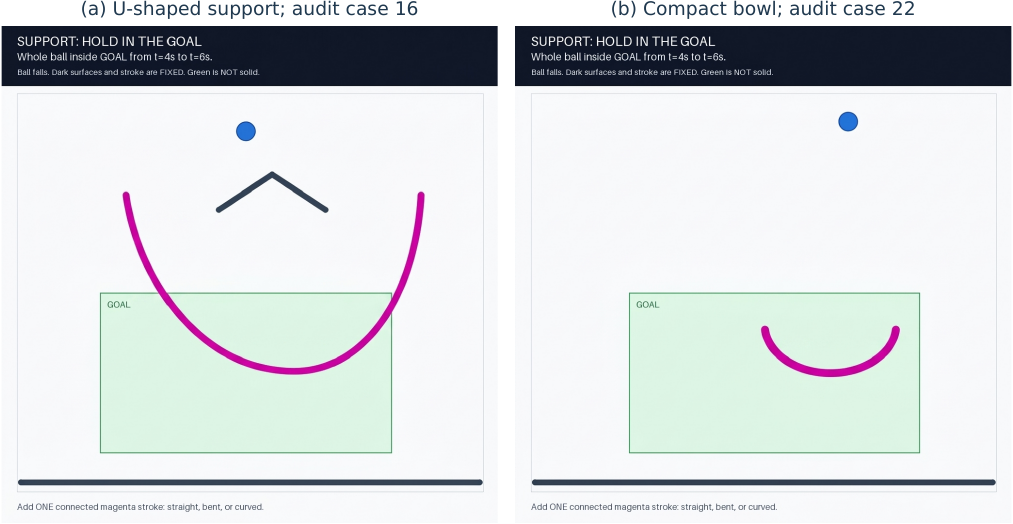}
\caption{\textbf{Full archived free-draw outputs for the two audited support examples.} Both execute successfully in the queried original world. The U-shaped support in (a) also succeeds in its counterpart; the compact bowl in (b) does not. One author judged both scenes preserved in the fixed audit. Their frozen automatic preservation labels remain inconclusive. In (b), functional width admissibility is established but nominal-width fidelity is uncertain. These are post-hoc qualitative examples, not new generations or a frequency estimate.}
\label{fig:supp-functional-alternatives}
\end{figure*}

These cases demonstrate executable support geometry, not permanent equilibrium or inferred model intentions. All output images and primary scores are unchanged. Visualization-only CPU replays reproduce the archived success and dwell values; final positions agree within $10^{-9}$ pixels. Figure~\ref{fig:supp-functional-alternatives} shows both full output worksheets.

\begin{figure}[t]
\centering
\includegraphics[width=\columnwidth]{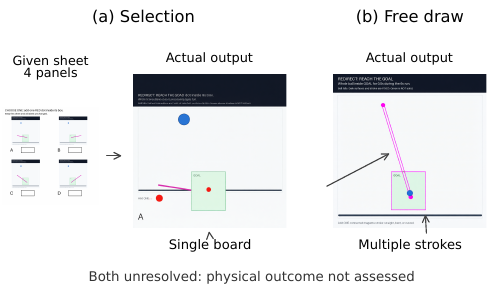}
\caption{\textbf{Unresolved is different from physical failure.} Actual Qwen responses: (a) one board replaces a four-panel sheet; (b) multiple strokes replace one requested stroke. Arrows annotate unchanged archived outputs. Both examples are frozen unresolved, selected before the human audit.}
\label{fig:supp-interface}
\end{figure}

Figure~\ref{fig:supp-interface} shows Qwen response examples corresponding to the unresolved counts reported in the main paper. Their unresolved labels distinguish a response that cannot be interpreted under the frozen protocol from an executable action that fails its goal.

\begin{figure*}[!t]
\centering
\includegraphics[width=.70\textwidth]{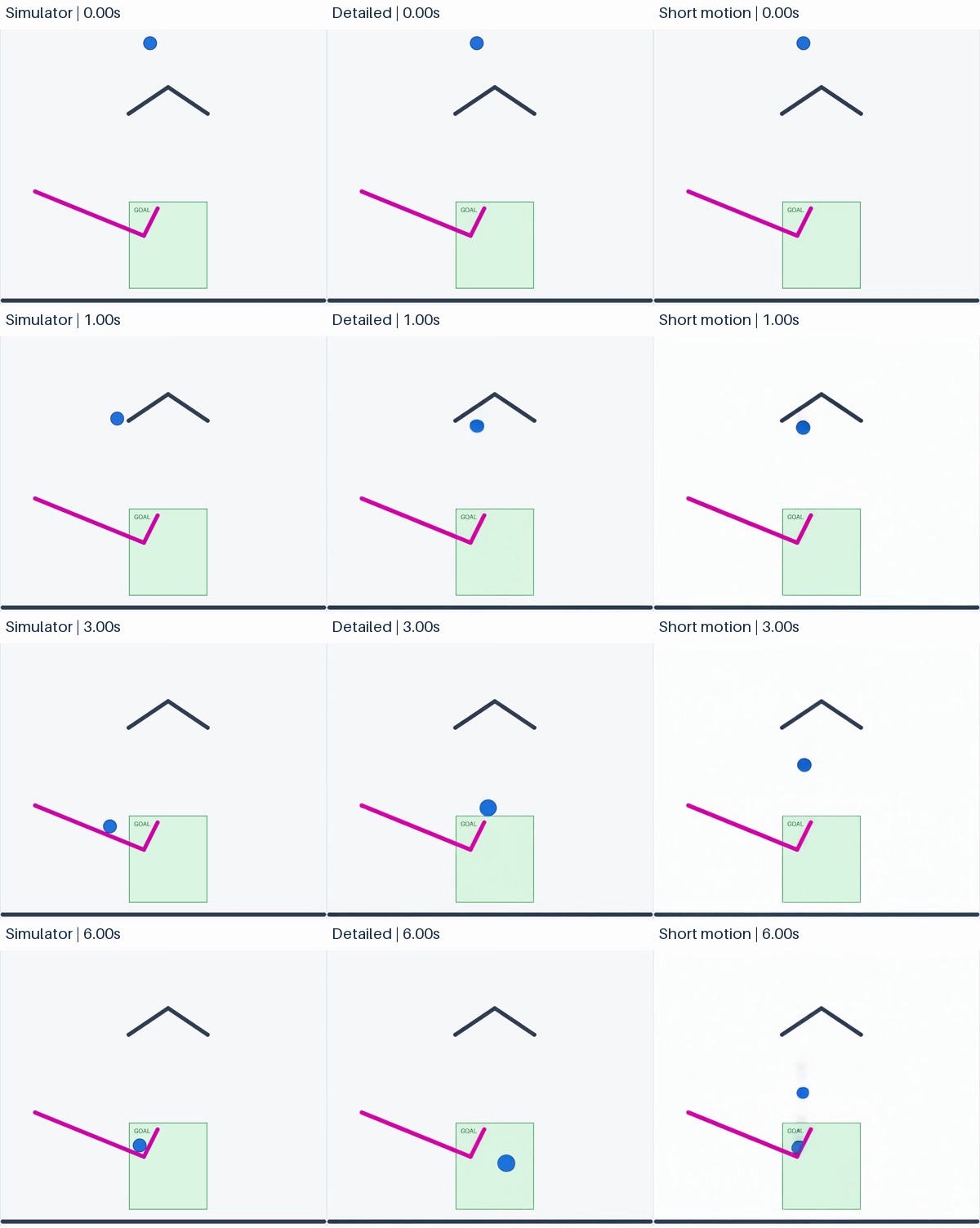}
\caption{A matching goal outcome need not imply matching motion. The simulator (left), detailed prompt (center), and short prompt (right) share the supplied redirection ball-position-with-fixed-deflector candidate~A and timestamps 0, 1, 3, and 6\,s. The detailed output has a resolved goal-pass that agrees with the simulator; its trajectory differs, including the positions at 1 and 3\,s. The short output remains unresolved. This is the only resolved successful-candidate agreement in the expansion, selected by that recorded criterion. Frames are scaled uniformly within each column. Generated motion is not a prediction made by the image editor.}
\label{fig:wan-new-goal}
\end{figure*}

\section{Video reference on eight additional states}
\label{sec:wan-newstates}
\subsection{Separate balanced cohort}
We add 32 clips on eight states not previously used for Wan: one state from each support/redirection and four-geometry stratum. These are existing main-study states, not new held-out worlds or eight tested counterfactual pairs. The documented simulator-only selection takes the lexicographically first eligible state~a in each stratum after excluding previously Wan-used pairs. Each state supplies its frozen successful candidate and one failing candidate, without filtering on generated outputs. Positive support candidates have at least 3\,s terminal dwell and positive redirection candidates at least 0.8\,s maximum dwell; negative thresholds are at most 1.5\,s and 0.25\,s, respectively. The negative preference is the other canonical X/Y candidate, then the first eligible letter. Candidate letters are arbitrary in this cohort; unlike the initial cohort, A is not always the successful candidate.

Each of the 16 candidate geometries is generated with both detailed and short prompts at seed 20261118. Geometry, seed, model/code revisions, preprocessing, sampler settings, and the 145-frame, 24-fps horizon are matched across prompt conditions; the prompts are those in Sec.~S11. Thus each prompt condition has eight simulator-successful and eight failing candidates. The initial 32-clip cohort instead has eight successful-candidate and 24 failing-candidate clips across two seeds. We retain both cohorts separately; the new clips are not 32 independent physical problems.

\subsection{Outcome agreement and observation limits}
The frozen scene-gated reader yields three agreements, two disagreements, and 27 unresolved clips (Table~\ref{tab:wan-new-outcomes}). Among the 16 successful-candidate clips, one agrees, two disagree, and 13 are unresolved; among 16 failing-candidate clips, two agree and 14 are unresolved. Removing the initial- and fixed-scene color gates, while retaining full-clip single-component tracking, resolves one additional disagreement. This outcome-only diagnostic does not certify original-object identity or physical validity.

\begin{table}[t]
\centering\small
\caption{Separate 32-clip expansion. Entries are agreement/disagreement/unresolved with simulator goal outcomes. Each prompt condition contains eight successful and eight failing candidates. The tiers retain the same tracker and temporal criterion.}
\label{tab:wan-new-outcomes}
\begin{tabular}{lcc}
\toprule
Prompt & Scene-gated & Outcome-only\\
\midrule
Detailed & 2/1/13 & 2/2/12\\
Short & 1/1/14 & 1/1/14\\
All & 3/2/27 & 3/3/26\\
\bottomrule
\end{tabular}
\end{table}

Twenty-six clips have at least one frame without a valid single-ball detection. Multiple blue components occur in 17 clips, radius-check rejections in 13, and missing detections in 12; these counts overlap. Nine clips trigger fixed-scene color-change flags, eight of which also have incomplete tracking. The remaining unresolved clip has a scene flag alone. These are automatic diagnostic flags, not independent human labels of duplication, deformation, or physical error. A stroke can split the visible region of one ball into components.

All 16 candidate outcomes and eight no-intervention outcomes reproduce in the CPU check. Nevertheless, the same video reader leaves 7/16 simulator-rendered reference clips unresolved when the correctly simulated ball leaves the crop. The nine resolved controls have compatible outcomes: seven goal-pass and two goal-not-met. One of eight successful-candidate controls and six of eight failing-candidate controls are unresolved. The full-clip gate therefore disproportionately withholds correct failing trajectories that exit the viewport; the resolved subset is not representative of all candidates. Fully visible center recovery passes for every control, with median errors below 0.74 source pixels. Thus coordinate recovery and simulator reproduction do not establish full-clip assessability. The 27 unresolved generated clips cannot all be attributed to incorrect model physics. All original labels are retained.

\subsection{Goal agreement versus motion fidelity}
The sole resolved goal-pass in this new cohort is the detailed-prompt redirection ball-position-with-fixed-deflector candidate~A, which also succeeds in the simulator (Fig.~\ref{fig:wan-new-goal}). The reader records 2.292\,s nominal goal dwell and 145/145 tracked frames, but normalized trajectory error is 10.16\%. Agreement on goal attainment does not imply an accurate path or collision sequence. The two outputs agreeing on failure are support free-fall candidate~D with the detailed prompt and support ball-position-with-fixed-deflector candidate~B with the short prompt. Their tracked balls move by at most 2.47 and 0.54 input pixels, respectively, despite the simulator's falling-ball motion. These examples demonstrate why a correct binary outcome alone is insufficient.

\begin{table}[t]
\centering\small
\caption{Conditional trajectory diagnostics for the additional cohort. Both errors are percentages of the input-crop diagonal. Macro nADE weights clips equally; pooled nADE weights compared frames equally. Compared frames are resolved detections among simulator-visible frames; per-clip counts range down to one.}
\label{tab:wan-new-trajectory}
\begin{tabular}{lcc}
\toprule
Prompt & Macro / pooled & Compared / visible\\
\midrule
Detailed & 17.33 / 23.80 & 1,209/1,776\\
Short & 22.97 / 23.83 & 1,459/1,776\\
All & 20.15 / 23.82 & 2,668/3,552\\
\bottomrule
\end{tabular}
\end{table}

Table~\ref{tab:wan-new-trajectory} uses the same timestamp-preserving trajectory diagnostic as Sec.~S11. No temporal alignment or rescaling is performed. Short prompts have greater comparison coverage (82.2\% versus 68.1\%) but larger macro error. Frame-pooled errors are nearly equal (23.80\% versus 23.83\%). The observed subsets and clip weights differ, so these numbers do not establish a prompt-level physics advantage. In an extreme case, a detailed redirection clip from the deflector-position stratum (a different state from Fig.~\ref{fig:wan-new-goal}) has only one tracked frame, at the start, yielding an apparently tiny 0.028\% error. Low error on a retained prefix is not evidence of accurate full-clip dynamics. Neither tier independently validates original-ball identity or physical time.

This expansion extends scene coverage while retaining the distinction between assessability, goal-outcome agreement, and trajectory fidelity. It does not rank image editors against video generators: image editors propose interventions executed by the simulator, whereas Wan predicts motion after receiving an intervention. Simulator trajectories cannot be credited as predictions of the image editor.

\end{document}